\documentclass[10pt,twocolumn]{article}
\pdfoutput=1

\usepackage[margin=0.75in,top=0.8in,bottom=0.85in,columnsep=0.25in]{geometry}
\usepackage{iftex}
\ifPDFTeX
  \usepackage[T1]{fontenc}
  \usepackage{lmodern}
\fi
\usepackage{microtype}
\usepackage{amsmath,amssymb,amsfonts,amsthm,mathtools}
\usepackage{booktabs}
\usepackage{multirow}
\usepackage{array}
\usepackage{graphicx}
\usepackage{xcolor}
\usepackage[numbers,sort&compress]{natbib}
\usepackage{enumitem}
\usepackage{titlesec}
\usepackage[font=small,labelfont=bf]{caption}
\usepackage[colorlinks=true,linkcolor=blue!60!black,citecolor=blue!60!black,urlcolor=blue!60!black]{hyperref}

\newif\ifpreprint
\preprinttrue

\newtheorem{proposition}{Proposition}
\newtheorem{corollary}{Corollary}
\newtheorem{lemma}{Lemma}
\newtheorem{remark}{Remark}

\newcommand{\ShadowHBMGiB}{2.6564\text{ GiB}}
\newcommand{\FPShadowHBMGiB}{1.3282\text{ GiB}}
\newcommand{\PLEHostGiB}{38.15\text{ GiB}}

\newcommand{\TLADualLockStates}{25{,}340}
\newcommand{\TLADualLockMutants}{5/5}
\newcommand{\TLADualLockDeadlocks}{0}

\newcommand{\ColdStartGPUHours}{3.121}

\newcommand{\QThreeSixTdConstSE}{0.031}

\newcommand{\QThreeSixTdConstChange}{-0.055}
\newcommand{\QFourTdZeroCV}{6.4907}

\newcommand{\QFourTdWinVsConst}{+0.015}
\newcommand{\QFourTdWinVsConstSE}{0.010}
\newcommand{\QFourTdWinVsZero}{+0.234}
\newcommand{\QFourTdWinVsZeroSE}{0.040}

\newcommand{\IFBenchThinkMainPP}{-2.17}
\newcommand{\IFBenchAnsMainPP}{-1.83}
\newcommand{\IFBenchBaseThinkTok}{6{,}610}
\newcommand{\IFBenchOldThinkTok}{5{,}806}

\newcommand{\maketopconftitle}[1]{%
  \twocolumn[{%
    \begin{@twocolumnfalse}
      \vspace*{-0.15in}%
      \noindent\rule{\textwidth}{1.5pt}\par
      \vspace{0.10in}%
      \begin{center}
        {\LARGE\bfseries OVERTONE: Decoupling Block-Diffusion Proposals from Evolving Autoregressive Backbones\par}
        \vspace{0.12in}%
        \noindent\rule{\textwidth}{0.6pt}\par
        \vspace{0.12in}%
        \ifpreprint
          {\normalsize\bfseries Fanzhe Wei \qquad Chenyu Wang \qquad Li Liu\par}
          \vspace{0.04in}%
          {\normalsize Metask Lab\par}
          \vspace{0.02in}%
          {\small\texttt{\{fanzhe.wei, rain, muriel.liu\}@metask.ai}\par}
        \else
          {\normalsize\bfseries Anonymous Authors\par}
          \vspace{0.03in}%
          {\small Paper under double-blind review\par}
        \fi
      \end{center}
      \vspace{0.12in}%
      \begin{center}
        {\normalsize\bfseries Abstract\par}
      \end{center}
      \vspace{-0.04in}%
      \begin{quote}
        \normalsize #1
      \end{quote}
      \vspace{0.16in}%
    \end{@twocolumnfalse}
  }]%
}

\begin{document}
\raggedbottom
\titleformat*{\section}{\large\bfseries\raggedright}
\titleformat*{\subsection}{\normalsize\bfseries\raggedright}
\setlength{\emergencystretch}{3em}

\maketopconftitle{%
Full-weight block-diffusion conversion rewrites each new autoregressive (AR) backbone, entangling its target distribution, tokens per round, and cost per round. We introduce \textsc{Overtone}, a block-diffusion proposal stream adding under $0.3\%$ parameters to a frozen AR parent ($0.51\%$ in our rank-128 long-context variant at identical resident shadow memory): a full-depth bidirectional adapter reads committed state without writing to it, while a lightweight recurrent sampler couples tokens within each block. The parent verifies every drafted token---preserving its target distribution in exact arithmetic---and doubles as teacher, so training needs only prompts and takes hours. Holding each parent's distribution fixed across consecutive 35B backbones isolates intra-block coupling from rejection-induced boundary shifts and reveals a simple rule: \emph{training buys tokens per round; the backbone sets their break-even price}. On Qwen3.6 that price is high, and both \textsc{Overtone} and full retraining trail AR; on Qwen4 it falls, and \textsc{Overtone} reaches $2.0\times$--$2.95\times$ AR decode speed across 4K--512K ($1.1\times$--$1.9\times$ end-to-end), transferring to vision and 4-bit quantization without retraining.%
}

\section{Introduction}
\label{sec:intro}
\begin{figure*}[!t]
\centering
\includegraphics[width=0.84\textwidth]{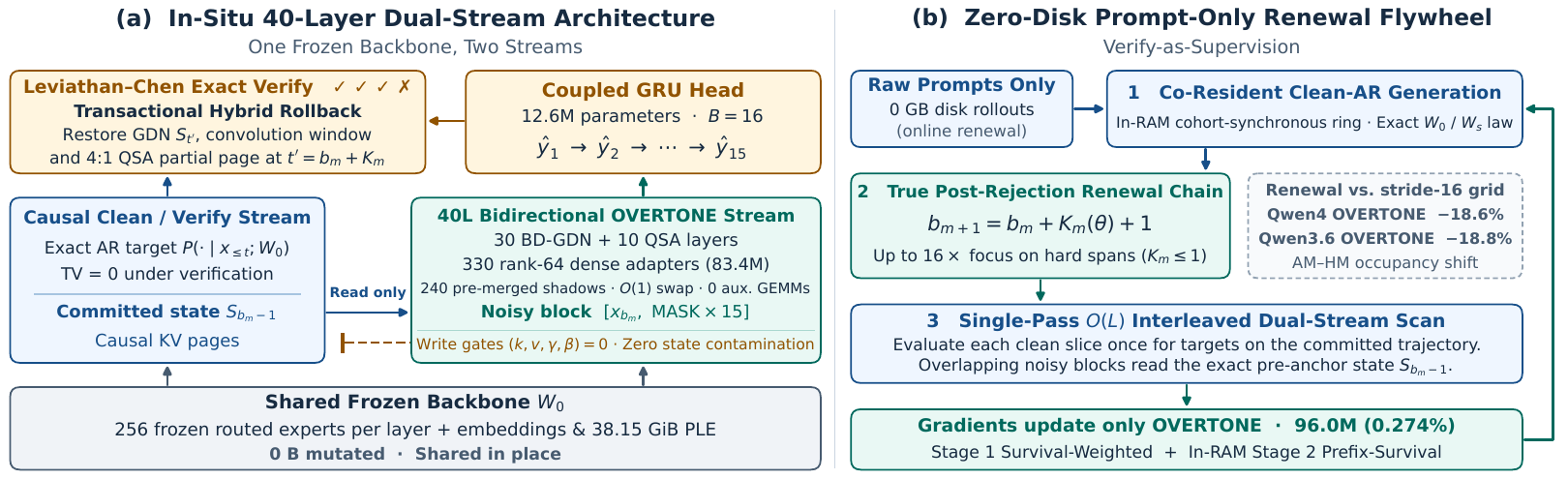}
\caption{\textbf{Read committed state without writing to it.} \textbf{(a)} The 40-layer \textsc{Overtone} proposal stream reads committed state of frozen parent $W_0$ under an identity transition on recurrent and sparse-attention memory; causal verification and transactional rollback restore hybrid state through the last accepted token ($\mathrm{TV}=0$ in exact arithmetic). \textbf{(b)} Rejection or full acceptance advances $b_{m+1}=b_m+K_m(\theta)+1$; one interleaved causal scan recovers committed teacher targets with $0$~GB rollout storage, updating $96.0$M parameters ($<0.3\%$ of 35B).}
\label{fig:scion_schematic}
\end{figure*}

\textbf{The co-evolution bottleneck.}
Autoregressive (AR) foundation models evolve rapidly across generations, acquiring linear-time recurrent memories, compressed sparse attention, million-token contexts, and native multimodal encoders. Dual-stream block-diffusion models such as Clover-35B \citep{clover2026preview} promise parallel multi-token generation over these hybrid backbones, yet full-weight post-training welds the diffusion stream to a single 70~GB checkpoint and shifts three quantities at once: the \emph{target distribution}, \emph{accepted progress per round}, and \emph{execution cost per round}. When Clover-35B rewrites every parameter of Qwen3.6---gaining on logic and formatting while dropping $7$--$8$~pp on frontier math and knowledge---no measurement on that checkpoint alone separates target drift from proposal quality or two-pass backbone cost.

\textbf{Decoupling proposals from a frozen parent.}
Exact speculative verification \citep{leviathan2023fast,chen2023accelerating} provides an experimental clamp: generators verified against the same causal policy emit the \emph{same distribution of language} while traversing different \emph{distributions of computation} (\S\ref{sec:law}). \textsc{Overtone} realizes this factorization on full-depth stateful sparse MoE backbones while adding under $0.3\%$ trained parameters ($96.0$M on 35B parents) and mutating zero base bytes (Figure~\ref{fig:scion_schematic}). A 40-layer \emph{bidirectional adapter} reads committed Gated-DeltaNet (GDN), sparse-attention, and MoE states without writing back (\S\ref{sec:arch_components}), while a lightweight \emph{recurrent sampler} couples intra-block tokens along a single chain without extra backbone passes or tree-ancestry masks (\S\ref{sec:arch_coupled_gru}). Unlike external shallow drafters requiring multi-layer verifier hidden states and dedicated KV caches \citep{li2025eagle3,liang2025dflash}---or one-layer MTP heads capped to four-token sparse windows---\textsc{Overtone} retains all 40 bidirectional layers in situ so block-diffusion co-evolves directly with each new hybrid AR parent (\S\ref{sec:related}).

\textbf{Coupling, endogenous renewal, and backbone pricing.}
Clamping the parent's target law separates two drivers of block progress. First, from a fixed prefix, coupling tokens across a 16-token block slightly trades first-slot greedy match ($93\%\to 91\%$) to multiply fifteenth-slot survival sevenfold, earning over half of its gain in the back half of the block (\S\ref{sec:exp_ablations}). Second, because rejections end rounds early, live renewal concentrates block starts on difficult spans, lowering realized progress $\sim\!19\%$ below fixed stride-$16$ grids while enabling hours-scale adaptation directly from raw prompts via one linear-time interleaved scan with $0$~GB rollout storage (\S\ref{sec:online_renewal}). Applying this identical recipe across Qwen3.6-35B-A3B and Qwen4-35B-A3B exposes the governing rule (\S\ref{sec:exp_systems}): on memory-light Qwen3.6, a 16-token round costs nearly six AR steps and rewriting $360\times$ more weights in Clover-35B buys $<0.5$ extra exact tokens, leaving both below fused single-GPU AR; on memory-heavier sparse Qwen4, per-step AR traffic halves the break-even bar, turning $4$--$9$ kept tokens/round into $2.0\times$--$2.95\times$ pure-decode speedup across 4K--512K contexts ($1.1\times$--$1.9\times$ end-to-end, where doubling pre-merged adapter rank adds zero resident HBM) with zero-retrain transfer to vision and 4-bit parents (\S\ref{sec:exp_transfer}).

\textbf{Contributions.}
\textbf{(1)}~A read-only 40-layer bidirectional adapter and single-chain recurrent sampler over stateful GDN, QSA, and MoE backbones with transactional rollback and $1.35$~GiB FP8 shadows (\S\ref{sec:architecture});
\textbf{(2)}~analytical and controlled separation of deep-slot coupling from rejection-induced boundary concentration, enabling $0$~GB prompt-only co-evolution (\S\ref{sec:online_renewal}); and
\textbf{(3)}~seven-suite $\pm 2.5$~pp macro equivalence ($14{,}772$ paired evals) across Qwen3.6 and Qwen4, same-stack pricing against Clover-35B, skipped-layer and Top-8 routing controls, and zero-retrain VLM and W4A16 transfer (\S\ref{sec:experiments}).

\section{Fixed-Target Block Generation}
\label{sec:law}
\begin{figure*}[t]
\centering
\includegraphics[width=.78\textwidth]{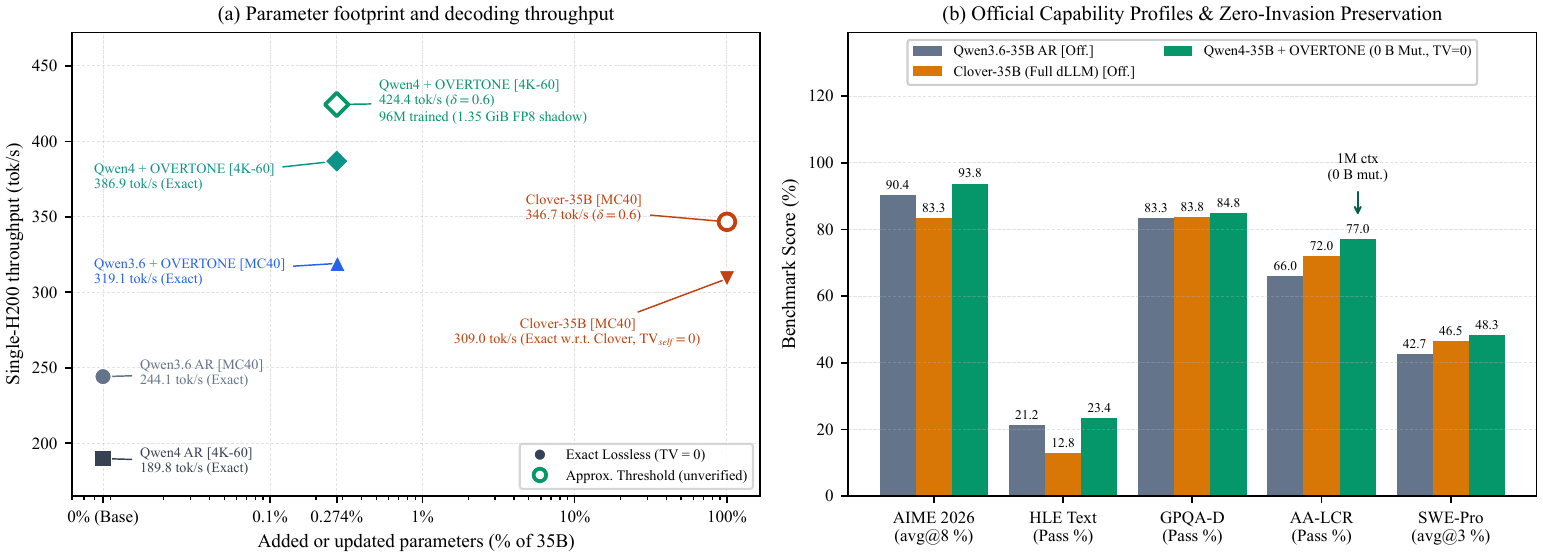}
\caption{\textbf{Parameter cost, throughput, and target preservation.} \textbf{(a)} Single-H200 throughput vs.\ updated parameter share (\textsc{Overtone}: $96$M trained, $1.35$~GiB FP8 shadow; Qwen3.6 MC40 and Qwen4 4K-60 slices are plotted for \emph{within-backbone} comparison only, with matched workloads in Table~\ref{tab:serving_pareto}); filled markers denote exact verification ($\mathrm{TV}=0$), open markers threshold decoding. \textbf{(b)} Full-weight Clover-35B shifts Qwen3.6 target scores \citep{clover2026preview}, motivating fixed-target pairing (\S\ref{sec:exp_qwen36}).}
\label{fig:pareto}
\end{figure*}

Any draft-and-verify block generator is governed by three quantities: the \emph{target} distribution it preserves, expected \emph{progress} committed per round, and relative round \emph{cost} (Figure~\ref{fig:pareto}). Target preservation is a correctness constraint; progress and cost determine speedup once that constraint holds.

\textbf{Renewal trajectory and exactness.}
Let $W_0$ denote the frozen parent (or $W_s$ with a committed target gate). Prefilling prompt $q=x_{0:P-1}$ initializes causal hybrid state and emits $x_P$ at boundary $b_0=P$. At round $m$, proposal $\theta$ drafts $S=B-1$ tokens from committed prefix $x_{\le b_m}$, and one causal pass evaluates target conditionals across all $B$ slots. If $K_m\in\{0,\dots,B-1\}$ consecutive candidates pass, appending a residual correction upon first rejection or a bonus token upon full acceptance advances $\kappa_m=K_m+1$ tokens:
\begin{equation}
  b_{m+1}=b_m+K_m(\theta)+1,\qquad b_0=P.
  \label{eq:renewal_step}
\end{equation}
On stateful hybrid models, exactness requires that drafting never mutate recurrent memory and rejection roll back all speculative state transitions cleanly.

\begin{proposition}[Exactness under transactional hybrid rollback]
\label{prop:exactness}
Suppose drafting leaves committed causal state unchanged, verification evaluates causal target conditionals $p_j$ on the proposed prefix under $W_s$ while advancing token-frequency penalty masks slot by slot, and rejection rolls back recurrent, convolutional, and sparse-attention state through $t'=b_m+K_m$. Then in exact arithmetic, deterministic greedy verification ($T=0$) and Top-$K_d$ maximal-coupling verification ($T>0$, accepting $\hat y_j\sim r_j$ with probability $\min\{1,p_j(\hat y_j)/r_j(\hat y_j)\}$ and resampling from $[p_j-r_j]_+/\sum_u[p_j(u)-r_j(u)]_+$ upon rejection) emit sequences distributed identically to sequential causal decoding, $P_{\mathrm{emit}}^{W_s,\theta}(\cdot\mid q)=P_{W_s}(\cdot\mid q)$.
\end{proposition}

At each reached slot, $\min(p_j,r_j)+[p_j-r_j]_+=p_j$ identically even when $r_j$ uses a sparse top-$K_d$ shortlist or reduced precision, while rollback restores the exact causal state invariant at $b_{m+1}$ (inductive proof, FP8 precision-asymmetry corollary, and Markov fault enumeration in Appendix~\ref{app:proof_p1}).

\textbf{Progress, cost, and break-even.}
With the target law clamped by Proposition~\ref{prop:exactness}, proposals vary only computation through two observables:
\textbf{(1)~Committed progress} $\bar{\kappa}_\theta=\mathbb{E}_{z\sim\mu_\theta}[m_\theta(z)]$, averaging local expected progress $m_\theta(b)=1+\sum_{j=1}^{B-1}\Pr_\theta(K\ge j\mid b)$ over prefix regimes $z_m=\psi(x_{\le b_m})$ visited under the stationary law $\mu_\theta$ of~\eqref{eq:renewal_step}; and
\textbf{(2)~Normalized round cost} $\rho_{\mathrm{dec}}=\overline{t}_{\mathrm{round}}/\overline{t}_{\mathrm{AR}}$ relative to one native AR decode step (with workload-level implied break-even $\rho_{\mathrm{eff}}:=\bar{\kappa}_\theta/S_{\mathrm{E2E}}$ including prefill and scheduling):
\begin{equation}
  S_{\mathrm{dec}} \;=\; \frac{\bar{\kappa}_\theta}{\rho_{\mathrm{dec}}} \;>\; 1 \quad\Longleftrightarrow\quad \bar{\kappa}_\theta \;>\; \rho_{\mathrm{dec}}.
  \label{eq:breakeven_law}
\end{equation}
Sections~\ref{sec:architecture}--\ref{sec:online_renewal} analyze how architecture and boundary renewal govern $\bar{\kappa}_\theta$ and $\rho_{\mathrm{dec}}$; \S\ref{sec:experiments} prices both across backbones.

\section{OVERTONE: One Backbone, Two Streams}
\label{sec:architecture}

\begin{table}[t]
\centering\footnotesize
\caption{\textbf{Proposal stream anatomy on a 35B hybrid MoE ($B{=}16$).} All 256 routed experts ($91.9\%$ of Qwen4 weights) stay frozen and shared; 35B/300B scaling projections in Appendix~\ref{sec:arch_scaling}.}
\label{tab:anatomy}
\setlength{\tabcolsep}{3.5pt}
\renewcommand{\arraystretch}{1.04}
\resizebox{\linewidth}{!}{%
\begin{tabular}{@{}lrrr@{}}
\toprule
Proposal Component & Trained Params & Resident HBM & Step Overhead \\
\midrule
40L Bidirectional Adapter & $83.40$M ($0.238\%$) & $1.35$~GiB (FP8)$^\dagger$ & $0.00$~ms inline \\
Recurrent Block Sampler & $12.63$M ($0.036\%$) & $0.02$~GiB (BF16) & $0.95$~ms graph \\
Draft KV / GDN Writes & $0$ & $0.00$~GiB & $0.00$~ms \\
\midrule
\textbf{Total Proposal Stream} & \textbf{$96.03$M ($0.274\%$)} & \textbf{$1.37$~GiB} & \textbf{$0.95$~ms + 1 pass} \\
\bottomrule
\end{tabular}}
\par\smallskip\raggedright{\scriptsize $^\dagger$Pre-merging 330 rank-64 adapters into 240 per-channel FP8 projections ($1.31$~GiB + $40.2$~MiB BF16 router gates + $<2.5$~MiB scales; vs.\ $2.66$~GiB BF16) eliminates inline LoRA GEMMs; doubling rank to $r{=}128$ ($178.6$M total, $0.51\%$) occupies the identical $1.35$~GiB shadow HBM.\par}
\end{table}

\textsc{Overtone} enforces one state contract: \emph{read every committed state, write none} (Table~\ref{tab:anatomy}). At boundary $b_m$, causal state covers $0\dots b_m-1$; slot~$0$ holds anchor $x_{b_m}$ followed by $S=B-1=15$ learned mask embeddings. One 40-layer \emph{bidirectional adapter} pass extracts block features, and a \emph{recurrent sampler} couples draws across all $15$ slots before one causal pass verifies all $B=16$ positions.

\subsection{Reading Without Writing: The Bidirectional Adapter}
\label{sec:arch_components}

\textbf{Identity transition on GDN layers.}
In the 30 GDN layers of Qwen3.6 and Qwen4, each head updates fast-weight matrix $S_t\in\mathbb R^{d_v\times d_k}$ \citep{yang2025gateddeltanet} via width-four causal convolutions producing $(q_t,k_t,v_t)$, decay $\alpha_t=\exp(\gamma_t)$, and write gate $\beta_t$:
\begin{equation}
\begin{aligned}
  S_t &= \alpha_t S_{t-1}(I - \beta_t k_t k_t^\top) + \beta_t v_t k_t^\top, \\
  o_t &= \sigma(z_t) \odot \mathrm{RMSNorm}(S_t q_t).
\end{aligned}
  \label{eq:gdn_recurrence}
\end{equation}
Across all $B$ draft slots, clamping $(k,v,\gamma,\beta)=(0,0,0,0)$ inside the transition sets $\alpha=1$ and $S_{\mathrm{post\text{-}draft}}=S_{b_m-1}$. Each slot $j$ queries pre-anchor memory $S_{b_m-1}q_j$ while running local convolutions in private buffers; per-head mixing scales fuse this readout with intra-block bidirectional attention and a right-looking conv residual without mutating $S_{b_m-1}$.

\textbf{Sparse attention, VLM coordinates, and coreset routing.}
In the 10 attention layers (full attention on Qwen3.6; 4:1 page-compressed QSA up to 1M context on Qwen4), draft queries attend jointly to committed history and all $B$ slots while writing zero KV entries. On Qwen4-VL (27-layer vision encoder frozen), applying 3D M-RoPE offsets only to draft query/key coordinates preserves cross-modal phase continuity under linear cache indexing. Rank-64 adapters attach only to shared attention, GDN, router-gate, and shared-expert matrices, leaving all 256 routed experts frozen; cumulative-probability coreset pruning ($\tau=0.92$, min $12$ experts/block) trims tail draft expert dispatches while keeping verification routing exact (Appendix~\ref{app:mechanistic_audit}).

\subsection{Coupling Within a Block: The Recurrent Sampler}
\label{sec:arch_coupled_gru}

\textbf{Why exact parallel marginals collapse.}
Parallel marginals $q_s^{\text{marg}}(\cdot \mid x_{\le b_m})$ propose independent draws $\prod_{s=1}^{S} q_s^{\text{marg}}(\hat{d}_s \mid x_{\le b_m})$. On two equiprobable branches $P(A^S\mid x_{\le b_m})=P(B^S\mid x_{\le b_m})=\frac{1}{2}$ ($A\ne B$) verified at $T>0$, even \emph{exact} marginals ($q_s^{\text{marg}}(A)=q_s^{\text{marg}}(B)=\frac{1}{2}$) diverge at $S=15$:
\emph{(i) Independent sampling ($T_d=T$)} passes slot~$1$ onto $\hat{d}_1\in\{A,B\}$ then halves survival each slot ($\Pr(K\ge k)=2^{-(k-1)}$, $\mathbb{E}[K]=2(1-2^{-S})\approx 2.0$);
\emph{(ii) Uncoupled cooling ($T_d\to 0$, e.g.\ $A^S$)} passes slot~$1$ with probability $\frac{1}{2}$ and matches remaining slots ($\mathbb{E}[K]=S/2=7.5$);
\emph{(iii) Coupled sampling ($T_d=T$)} draws $\hat{d}_1\sim\mathrm{Unif}\{A,B\}$ and locks $\hat{d}_{s}=\hat{d}_1$ for $s\ge 2$, reaching $\mathbb{E}[K]=S=15.0$.
Uncoupled drafters must therefore cool toward greedy decoding, whereas token conditioning multiplies deep-slot survival and unlocks $T_d>0$ sampling (\S\ref{sec:exp_ablations}).

\textbf{Single-chain pre-projected recurrence.}
To factorize proposals into $r_{\theta,\psi}(\hat{d}_{1:S}\mid x_{\le b_m})=\prod_{s=1}^{S} r_s(\hat{d}_s\mid x_{\le b_m},\hat{d}_{<s})$ without a second backbone pass, the sampler scores each slot's top-$K$ shortlist $\mathcal{C}_s=(c_{s,1},\dots,c_{s,K})$ from adapter state $h_s\in\mathbb{R}^H$, logits $\ell_{s,1:K}$, and 4D uncertainty summary $\phi_s$. Writing $\mathrm{RN}$ for $\mathrm{RMSNorm}$, one parallel pre-pass projects slot features and attention-pools initial state $g_0\in\mathbb{R}^d$:
\begin{equation}
\begin{aligned}
  u_s &= W_h\,\mathrm{RN}(h_s) + W_{\text{stat}}\phi_s + b_{\text{stat}} + e^{\text{slot}}_s, \\
  g_0 &= \tanh\!\Bigl(\mathrm{RN}\Bigl(\textstyle\sum_{s=1}^{S}\mathrm{softmax}_s(w_{\text{pool}}^\top u_s)\,u_s\Bigr)\Bigr).
\end{aligned}
\label{eq:gru_preproj}
\end{equation}
Seeded with $\hat{d}_0=x_{b_m}$, a one-layer GRU ($d=1024$) unrolls $S=15$ steps in one static CUDA Graph ($0.95$~ms/round, zero host sync), embedding $\hat{d}_{s-1}$ via frozen table $E$:
\begin{equation}
\begin{aligned}
  x_s &= \mathrm{SiLU}\!\bigl(\mathrm{RN}\bigl(W_e\,\mathrm{RN}(E[\hat{d}_{s-1}]) + u_s\bigr)\bigr), \\
  g_s &= \mathrm{GRUCell}(x_s,\,g_{s-1}), \quad \Delta h_s = W_{\text{out}}\,\mathrm{RN}(g_s), \\
  \tilde{\ell}_{s,k} &= \ell_{s,k} + \langle \Delta h_s,\, W_{\text{head}}[c_{s,k}]\rangle \quad (1\le k\le K).
\end{aligned}
\label{eq:gru_step}
\end{equation}
Zero-initializing $W_{\text{out}}$ matches the uncoupled adapter at step~$0$; single-chain output verifies across $B=16$ causal slots without tree masks and narrows zero-shot to $B(c)\in\{16,8,4\}$ under concurrency.

\subsection{Precision-Asymmetric Shadows and Rollback}
\label{sec:arch_shadow}
\label{sec:arch_rollback}

Because causal verification alone fixes the target law (Proposition~\ref{prop:exactness}), rank-64 adapters are pre-merged into dense draft projections and quantized per channel to FP8 (E4M3):
\begin{equation}
 W_{\text{draft}}^{\text{fp8}},\,s_{\text{ch}} = \mathcal{Q}_{\text{E4M3}}\!\left(W_0^{\text{fp32}} + s\,B_{\text{lora}}^{\text{fp32}} A_{\text{lora}}^{\text{fp32}}\right),
 \label{eq:fp8_shadow_premerge}
\end{equation}
halving shadow HBM from $2.66$ to $1.35$~GiB while keeping BF16 verification untouched---and making resident shadow memory and inline draft latency invariant to adapter rank $r$ (\S\ref{sec:exp_systems}). Verification stages $B$ causal steps from $\mathcal{S}(x_{0:b_m-1})$; after $K_m$ acceptances, commit retains state through $t'=b_m+K_m$---restoring GDN matrix $S_{t'}$ and width-four conv window, and rolling QSA back to $\lfloor(t'+1)/4\rfloor$ finalized pages plus the $(t'+1)\bmod 4$ ring buffer (Appendix~\ref{app:proof_p1}). Optional threshold $\delta\in(0,1]$ accepts non-control tokens with $p_j(\hat{d}_j)\ge\theta_j(\delta)$, interpolating between exact greedy ($\delta=0$) and $0.6\exp(-H_j)$ ($\delta=0.6$).

\section{Learning at Endogenous Block Boundaries}
\label{sec:online_renewal}

Coupling governs how far a block survives from a fixed prefix; verification governs which prefix the next block visits. Because a stride-$B$ grid steps uniformly by $B$---even where live rejection advances by one token---optimizing $\bar{\kappa}_\theta=\mathbb{E}_{z\sim\mu_\theta}[m_\theta(z)]$ requires modeling both local survival $m_\theta$ and boundary occupancy $\mu_\theta$.

\subsection{Prefix Survival and Two-Stage Objectives}
\label{sec:p2_loopd}
\label{sec:law_coupling}

At slot $j\in\{1,\dots,B-1\}$ from boundary $b$ and accepted prefix $y_{1:j-1}$, let $p_j$ and $q_j$ have $\mathrm{TV}_j=\frac12\|p_j-q_j\|_1$ and overlap $\alpha_j=1-\mathrm{TV}_j$.

\begin{proposition}[Block acceptance identity and survival sensitivity]
\label{prop:survival}
Under maximal slotwise coupling with overlap $\alpha_j=1-\mathrm{TV}_j$ and overlap transition law $\bar p_j(v)=\min(p_j(v),q_j(v))/\alpha_j$, expected accepted length $K=m_\theta(b)-1$ satisfies
\begin{equation}
\begin{aligned}
  \mathbb{E}[K] &= \sum_{j=1}^{B-1} \mathbb{E}_{\bar{p}}\!\left[\prod_{i=1}^{j} (1 - \mathrm{TV}_i)\right] \\
  &\ge \sum_{j=1}^{B-1} \max\!\left(0,\; 1 - \sum_{i=1}^{j} \mathbb{E}_{\bar{p}}[\mathrm{TV}_i]\right).
\end{aligned}
  \label{eq:p2_identity}
\end{equation}
For fixed overlaps $\alpha_{1:B-1}$, the sensitivity of $g(\alpha_{1:B-1})=\sum_{k=1}^{B-1}\prod_{i=1}^k \alpha_i$ to slot $j$ factors into upstream survival $S_{j-1}=\prod_{i=1}^{j-1}\alpha_i$ and downstream unlock potential $1+R_{j+1}=1+\sum_{k=j+1}^{B-1}\prod_{i=j+1}^k\alpha_i$:
\begin{equation}
  \frac{\partial g(\alpha_{1:B-1})}{\partial (1 - \mathrm{TV}_j)} = S_{j-1}\bigl(1 + R_{j+1}\bigr), \quad S_0=1,\; R_B=0.
  \label{eq:p2_sensitivity}
\end{equation}
\end{proposition}

\textbf{Two-stage objectives.}
By~\eqref{eq:p2_sensitivity} (Appendix~\ref{app:proof_p2}), slot $j$ pays off only when earlier slots survive ($S_{j-1}$) and unlocks $1+R_{j+1}$ tokens. Stage~1 trains the adapter via \emph{survival-weighted distribution matching} (with delimiter calibration $\ell_{\mathcal{C}}$):
\begin{equation}
\begin{aligned}
  \mathcal{L}_{\mathrm{stage1}}(\theta) = \mathbb{E}_{b, j}\!\Bigl[w_{b,j}\!\Bigl(&\|p_j - q_j^\theta\|_1 + \lambda_{\mathrm{KL}}\mathrm{KL}(p_j \| q_j^\theta) \\
  &\!+ \lambda_{\mathrm{CE}}\mathrm{CE}(y_j^{\star}, q_j^\theta) + \lambda_{\mathrm{ctrl}}\ell_{\mathcal{C}}(j)\Bigr)\!\Bigr].
\end{aligned}
  \label{eq:loopd_loss}
\end{equation}
Stage~2 freezes $h_{1:B-1}$ and trains the recurrent sampler over top-$K$ shortlists via division-free \emph{prefix-survival optimization}, a likelihood surrogate for cumulative survival along teacher paths $y^\star$ ($p_{\psi,s}^\star = r_\psi(y_s^\star\mid h_{1:B-1},y_{1:s-1}^\star)$):
\begin{equation}
  \mathcal{L}_{\mathrm{stage2}}(\psi) = \mathcal{L}_{\mathrm{CE}}(\psi) - \lambda_{\mathrm{surv}} \sum_{m=1}^{B-1} \exp\!\Bigl(\textstyle\sum_{s=1}^{m} \log p_{\psi, s}^\star\Bigr),
  \label{eq:elpo_loss}
\end{equation}
while logged teacher-path ratios $a_j(y)=\min\{1,r_j(y_j\mid y_{<j})/p_T(y_j\mid y_{<j})\}$ calibrate per-slot draft temperatures $T_d(1\dots S)$ without sampling variance via~\eqref{eq:teacher_path_acceptance} (Appendix~\ref{app:proof_p2}).

\begin{figure*}[t]
  \centering
  \includegraphics[width=0.74\textwidth]{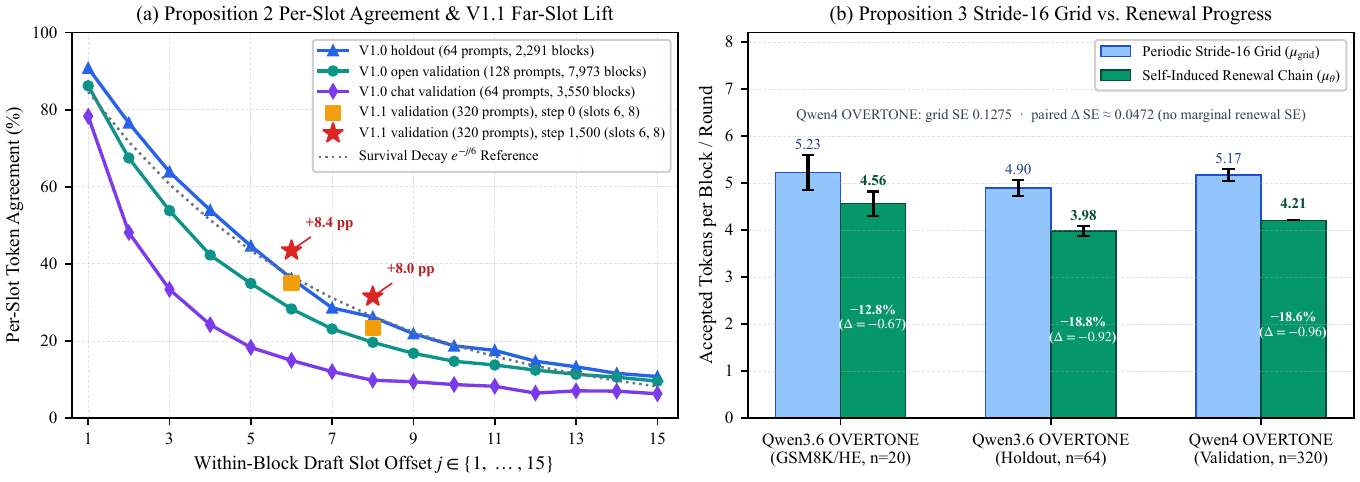}
  \caption{\textbf{Marginal slot agreement vs.\ endogenous renewal boundaries.}
  \textbf{(a)} Per-slot agreement rises across deep slots during Stage~1 on Qwen4, yet marginal agreement overstates prefix survival under independent errors (Proposition~\ref{prop:survival}).
  \textbf{(b)} Moving from stride-$16$ grids (kept/blk) to live self-renewal (kept/rd) lowers progress by $12.8\%$--$18.8\%$ across Qwen3.6 and Qwen4 as rejections concentrate starts on hard spans (Proposition~\ref{prop:renewal}).}
  \label{fig:propositions}
\end{figure*}

\subsection{Endogenous Boundary Concentration}
\label{sec:renewal_packing}

Let $z_m=\psi(x_{\le b_m})\in\mathcal{Z}$ denote a finite prefix-regime state along~\eqref{eq:renewal_step}, and partition a long response into piecewise-homogeneous spans $\{I_s\}$ of length $|I_s|\gg B$, token share $\pi_s$, and span-constant local mean progress $m_\theta(b)\equiv m_s\in[1,B]$ for $b\in I_s$, compared against a random-phase stride-$B$ grid ($b_0^{\mathrm{grid}}=P+U$, $U\sim\mathrm{Unif}\{0,\dots,B-1\}$).

\begin{proposition}[Renewal boundary concentration]
\label{prop:renewal}
If the embedded regime chain $\{z_m\}_{m\ge 0}$ on finite $\mathcal{Z}$ is ergodic with stationary law $\mu_\theta$ and local expected progress $m_\theta(z)$, empirical round progress converges almost surely to $\bar{\kappa}_\theta=\mathbb{E}_{z\sim\mu_\theta}[m_\theta(z)]$. Across piecewise-homogeneous spans $\{I_s\}$ with $m_\theta(b)\equiv m_s$ on $I_s$, live renewal visits boundaries at per-token intensity $\rho_\theta(I_s)=1/m_s+\mathcal{O}(B/|I_s|)$ versus $\rho_{\mathrm{grid}}(I_s)=1/B$ on the random-phase stride-$B$ grid; hence as $\min_s |I_s|/B\to\infty$ (up to an $\mathcal{O}(\sum_s\pi_s B/|I_s|)$ cross-span boundary remainder), boundary visits concentrate on hard spans by factor $B/m_s$ and realized progress obeys
\begin{equation}
\begin{aligned}
  \frac{\rho_\theta(I_s)}{\rho_{\mathrm{grid}}(I_s)} &= \frac{B}{m_s}\in[1,B], \\
  \mathbb E_{\mathrm{renewal}}[\kappa] &= \Bigl(\sum_s\frac{\pi_s}{m_s}\Bigr)^{-1} \le \sum_s\pi_s m_s = \mathbb E_{\mathrm{grid}}[\kappa],
\end{aligned}
  \label{eq:occupancy_ratio}
\end{equation}
with strict inequality whenever $m_s$ varies across positive-weight spans.
\end{proposition}

Proposition~\ref{prop:renewal} (Appendix~\ref{app:proof_p3_p4}) explains why fixed grids overstate live progress (Figure~\ref{fig:propositions}b): a $K=0$ stall span receives up to $B\times$ ($16\times$ at $B=16$) higher boundary density.

\subsection{Interleaved Packing and Zero-Disk Co-Evolution}
\label{sec:stability_controls}
\label{sec:dual_lock}

Overlapping $B$-token renewal windows ($K_m<B-1$) cost $\mathcal{O}(M'C)$ to recompute separately over length $C$, while reusing post-rejection verifier logits conditions targets beyond $K_m+1$ on discarded draft tokens \citep{liu2024osd}. \textsc{Overtone} recovers exact committed teacher targets in one $\mathcal{O}(C+M'B)$ \emph{interleaved scan}: causal tokens advance state to $\mathcal{S}(x_{0:b_m-1})$ while zero-write noisy blocks branch from $\mathcal{S}(x_{0:b_m-1})$. With the frozen parent co-resident on GPU, \emph{zero-disk prompt-only co-evolution} generates teacher rollouts in host RAM from raw prompts and updates online at stop-gradient renewal boundaries (Appendix~\ref{app:verification_ledgers}).

\section{Experimental Evaluation}
\label{sec:experiments}

\textbf{Protocol and observables.}
Every experiment reports: (i) \emph{offline grid progress} $m_\theta$ (\emph{kept/blk}) on stride-$16$ teacher anchors; (ii) \emph{online renewal progress} $\bar{\kappa}_\theta$ (\emph{kept/rd}) along live trajectories; and (iii) \emph{matched-stack throughput} $S_{\mathrm{E2E}}$ (\emph{tok/s} and speedup vs.\ native AR on the identical single-H200 SGLang~1.0.0 server \citep{zheng2024sglang}, $tp=1$, radix cache off, CUDA Graphs captured), distinguished from pure-decode speedup $S_{\mathrm{dec}}=\bar{\kappa}_\theta/\rho_{\mathrm{dec}}$ (short $512$-token caps amortize prompt prefill over fewer rounds than $4$K decoding). Target fidelity is tested across seven suites: AIME26, ZebraLogic \citep{lin2025zebralogic}, GPQA-D \citep{rein2024gpqa}, IFBench \citep{pyatkin2025ifbench}, SciCode \citep{tian2024scicode}, LiveCodeBench-v6 \citep{jain2025livecodebench}, and BFCL-v4 \citep{yan2024bfcl} ($T=0$ on BFCL-v4; otherwise $T=0.6$ with release penalties; 17-suite ledger including MMLU-Pro \citep{wang2024mmlupro}, HLE \citep{phan2025hle}, $\tau^3$-Bench \citep{yao2024taubench}, and SWE-bench \citep{jimenez2024swebench} in Appendix Table~\ref{tab:clover17_panorama}), gated via prespecified seven-suite paired cluster-bootstrap TOST ($\alpha=0.05$, $\pm 2.5$~pp).

\subsection{Target Preservation Across Generations}
\label{sec:exp_qwen36}

\begin{table*}[t]
\centering
\caption{Target distribution preservation across two consecutive 35B hybrid generations under exact verification.}
\label{tab:main_preservation}
\footnotesize\setlength{\tabcolsep}{4pt}
\resizebox{\textwidth}{!}{%
\begin{tabular}{@{}lcccccccc@{}}
\toprule
Generation / Generator & AIME26 & GPQA-D & IFBench & SciCode & ZebraLogic & LCB-v6 & BFCL-v4 & Kept/rd \\
\midrule
\multicolumn{9}{@{}l}{\textbf{A. Qwen3.6-35B-A3B} ($7{,}386$ paired evaluations, $1\times$H200 SGLang~1.0.0, $T{=}0.6$ [$0.0$ on BFCL-v4], $0$~B base writes)} \\
Frozen Parent AR & 92.92 & 84.34 & 60.00 / 66.33 & 27.78 & 96.90 & 76.65 & 62.16 & -- \\
$+$ \textsc{Overtone} ($96.0$M, $0.28\%$, $\mathrm{TV}{=}0$) & 93.33 & 85.35 & 58.00 / 64.00 & 26.74 & 96.20 & 77.31 & 62.69 & 3.74 \\
Paired $\Delta$ (95\% CI, pp) & +0.42 [-2.08,+2.92] & +1.01 [-2.53,+4.55] & -2.00 [-6.33,+2.33] & -1.04 [-4.69,+2.76] & -0.70 [-1.90,+0.50] & +0.66 [-2.64,+3.96] & +0.54 [-0.96,+2.07] & -- \\
\midrule
\multicolumn{9}{@{}l}{\textit{Pooled 7-suite equivalence:}\quad micro -0.03 [-0.64,+0.58] (TOST $p$ <0.001), equal-suite macro -0.16 [-1.33,+0.98] (TOST $p$ <0.001)} \\
\midrule
\multicolumn{9}{@{}l}{\textbf{B. Qwen4-35B-A3B} ($7{,}386$ paired evaluations, $1\times$H200 SGLang~1.0.0, $T{=}0.6$ [$0.0$ on BFCL-v4], $0$~B base writes)} \\
Frozen Parent AR & 91.25 & 86.36$^{\text{arch}}$ & 44.00 / 53.67$^{\text{arch}}$ & 31.94 & 91.00 & 68.94$^{\text{arch}}$ & 57.62$^{\text{arch}}$ & -- \\
$+$ \textsc{Overtone} ($96.0$M, $0.27\%$, $\mathrm{TV}{=}0$) & 90.42 & 85.86 & 45.33 / 52.67 & 31.94 & 90.20 & 68.28 & 62.00 & 4.52 \\
Paired $\Delta$ (95\% CI, pp) & -0.83 [-3.75,+2.08] & -0.51 [-4.55,+3.54] & +1.33 [-3.33,+6.00] & +0.00 [-4.32,+4.27] & -0.80 [-3.20,+1.60] & -0.66 [-4.63,+3.30] & +4.38 [+2.57,+6.17] & -- \\
\midrule
\multicolumn{9}{@{}l}{\textit{Pooled 7-suite equivalence:}\quad micro +4.20 [+3.23,+5.12] (TOST $p$ 1.000), equal-suite macro +0.42 [-0.94,+1.73] (TOST $p$ 0.001)} \\
\bottomrule
\end{tabular}}
\par\smallskip\raggedright{\scriptsize Scores are percentages ($n{=}240$ AIME26 avg@8, $198$ GPQA-D, $300$ IFBench strict/loose, $288$ SciCode subproblems, $1{,}000$ ZebraLogic, $454$ LiveCodeBench-v6, $4{,}706$ BFCL-v4). Paired differences use strict IFBench and the BFCL composite (raw BFCL for micro pooling). $^{\text{arch}}$ marks archived zero-penalty AR. Full per-suite TOST $p$-values, truncation rates, official Clover-35B references, cross-host AR retests, and 100-prompt 1-ULP audits appear in Appendix Tables~\ref{tab:qwen36_4arm} and~\ref{tab:qwen4_step1_paired}.\par}\vspace{-3pt}
\end{table*}

Full-weight post-training in Clover-35B shifts generative policy relative to Qwen3.6 ($+17.2$~pp ZebraLogic, $+11.0$~pp IFBench, $-7.1$~pp AIME26; Appendix Table~\ref{tab:qwen36_4arm}), whereas exact verification holds \textsc{Overtone} to each frozen parent across $14{,}772$ paired evaluations (Table~\ref{tab:main_preservation}). On Qwen3.6 ($\bar{\kappa}_\theta=3.74$ kept/rd), all seven paired 95\% CIs span zero, passing $\pm 2.5$~pp TOST on pooled micro ($-0.03$~pp, $p<0.001$) and equal-suite macro ($-0.16$~pp, $[-1.33,+0.98]$, $p<0.001$; $n=1{,}000$ ZebraLogic $p=0.003$). On Qwen4 ($\bar{\kappa}_\theta=4.52$ kept/rd), all six contemporaneous non-BFCL 95\% CIs span zero (exact $31.94\%$ SciCode tie) and equal-suite macro reaches $+0.42$~pp ($[-0.94,+1.73]$, TOST $p=0.001$; $-0.24$~pp across six contemporaneous suites, $p=0.002$), while pooled micro $+4.20$~pp reflects pairing live BFCL-v4 against an archived zero-penalty AR baseline (Appendix Table~\ref{tab:qwen4_step1_paired}). A 100-prompt BF16 tie-margin audit confirms batched greedy divergence hazard matches native AR ($0.0268$ vs.\ $0.0293$, $p=0.271$).

\subsection{Intra-Block Coupling and Endogenous Renewal}
\label{sec:exp_ablations}

\begin{table*}[t]
\centering
\caption{Four-rung causal decomposition of intra-block proposal coupling on Qwen4-35B-A3B.}
\label{tab:main_coupling_ladder}
\footnotesize\setlength{\tabcolsep}{4pt}
\resizebox{\textwidth}{!}{%
\begin{tabular}{@{}lllcccc@{}}
\toprule
Proposal Rung (Qwen4, $B{=}16$) & Added Params & Intra-Block Conditioning \& Objective & Open Val ($n{=}320$) & Reasoning ($n{=}64$) & Dialogue ($n{=}64$) & Step $\Delta$ (Open / Reas.) \\
\midrule
0. Uncoupled Bidirectional Adapter & 0 & Parallel slot marginals (Stage 1) & 5.189 $\pm$ 0.126 & 4.718 $\pm$ 0.158 & 2.724 $\pm$ 0.055 & -- \\
1. Equal-Capacity Token-Blind MLP & 12.59M & $\hat{d}_{s-1}{\equiv}0$, prefix-survival opt.\ (capacity + obj.) & 5.784 $\pm$ 0.160 & 4.816 $\pm$ 0.167 & 2.715 $\pm$ 0.057 & +0.596 ($z{=}+15.42$) / +0.098 ($z{=}+3.47$) \\
2. First-Order Token-Conditioned MLP & 12.59M & $\hat{d}_{s-1}$ conditioned, prefix-survival opt. & 6.922 $\pm$ 0.198 & 5.797 $\pm$ 0.220 & 3.032 $\pm$ 0.078 & +1.138 ($z{=}+28.22$) / +0.981 ($z{=}+13.40$) \\
3. Full-Prefix Recurrent Sampler & 12.63M & Recurrent $g_{s-1}$ prefix, prefix-survival opt. & 7.220 $\pm$ 0.210 & 5.996 $\pm$ 0.240 & 3.032 $\pm$ 0.077 & +0.298 ($z{=}+16.66$) / +0.199 ($z{=}+4.31$) \\
\bottomrule
\end{tabular}}
\par\smallskip\raggedright{\scriptsize All four rungs share the frozen Qwen4-35B-A3B backbone and identical Stage-1 adapter features ($2{,}223{,}736$ cached training blocks, $6$ epochs, EMA $0.995$). Entries report committed tokens per block ($m_\theta$, kept/blk $\pm$ cluster SE). Clamping $\hat{d}_{s-1}\equiv 0$ isolates pure capacity and Stage-2 objective recalibration; restoring intra-block token conditioning accounts for 70.7\% of the $+2.031$ open-validation gain (92.4\% on reasoning and $100\%$ on dialogue). Five-fold draft-temperature cross-validation and Qwen3.6 package comparisons appear in Appendix Table~\ref{tab:law_coupling}.\par}\vspace{-3pt}
\end{table*}

\begin{figure*}[t]
  \centering
  \includegraphics[width=0.76\textwidth]{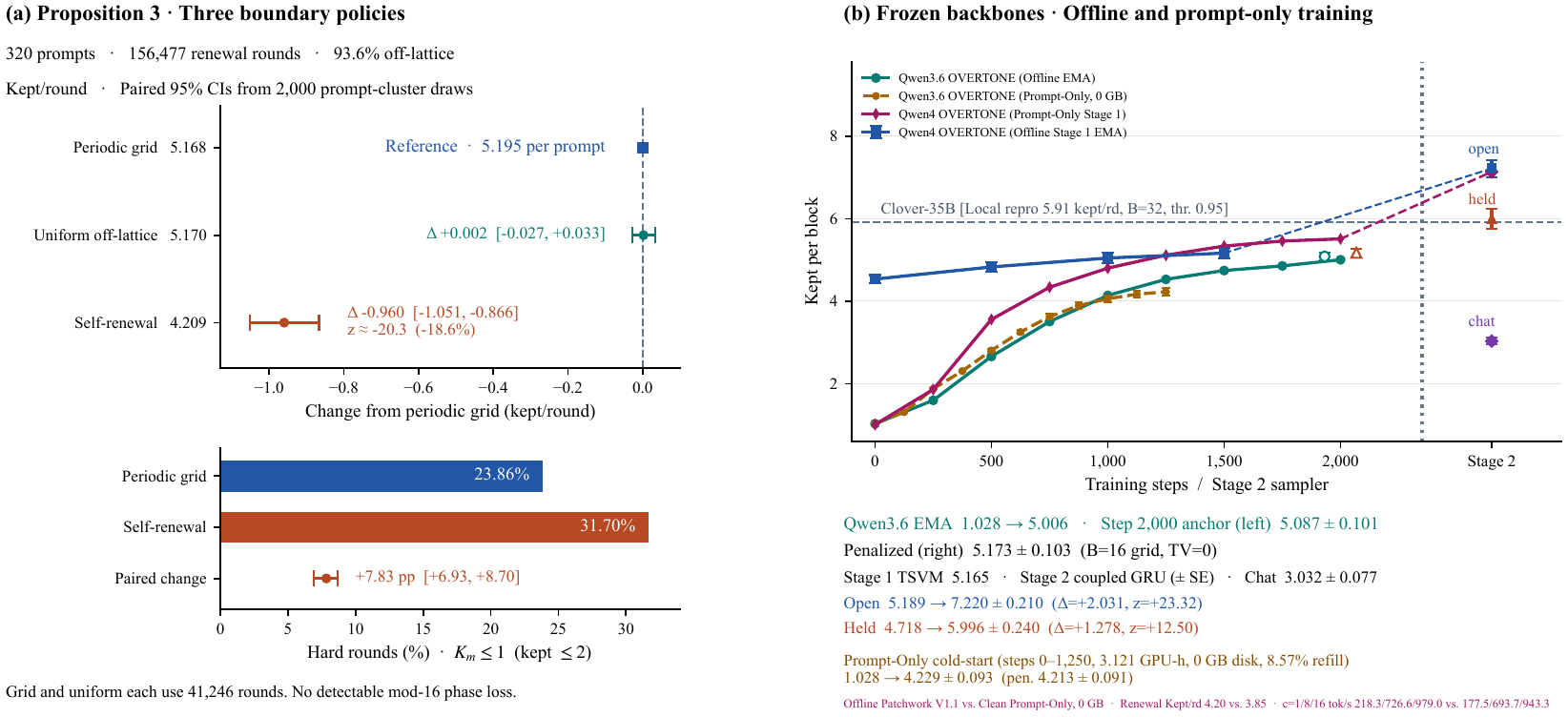}
  \caption{\textbf{Renewal boundary shift and zero-disk prompt-only co-evolution.}
  \textbf{(a)} Paired 320-prompt Qwen4 evaluation across periodic stride-16 grids, uniform off-lattice starts, and live self-renewal (Proposition~\ref{prop:renewal}).
  \textbf{(b)} Stride-16 validation progress (kept/blk) for offline vs.\ $0$~GB prompt-only training: Qwen3.6 cold-starts $1.03\to 4.23$ in $\ColdStartGPUHours$ GPU-h, and 1M Qwen4 reaches $5.51$ (Stage~1) and $7.14\pm 0.20$ (Stage~2), matching offline $7.22$ kept/blk.}
  \label{fig:learning_curves}
\end{figure*}

\textbf{Four-rung coupling attribution ($m_\theta$).}
Table~\ref{tab:main_coupling_ladder} separates capacity and Stage~2 loss recalibration from token conditioning on identical Qwen4 Stage~1 shards. Over the uncoupled adapter ($5.189$ kept/blk on open validation), an equal-capacity $12.59$M \emph{token-blind} MLP ($\hat{d}_{s-1}\equiv 0$) adds $+0.596$ on open validation, $+0.098$ on reasoning, and $-0.010$ on dialogue. Restoring immediate predecessor $\hat{d}_{s-1}$ in the identical $12.59$M MLP jumps $+1.138$ ($z=+28.22$) on open validation and $+0.981$ on reasoning, and full recurrence $g_{s-1}$ in the $12.63$M GRU adds $+0.298$ ($7.220$ kept/blk, $z=+16.66$). Token conditioning thus drives $70.7\%$ of Stage~2 gain on open validation, $92.4\%$ on reasoning, and $100\%$ on dialogue. On Qwen3.6 (Appendix Table~\ref{tab:law_coupling}), coupling trades slight slot-1 greedy match ($92.71\%\to 91.00\%$) to multiply slot-15 survival $7.01\times$ ($1.63\%\to 11.42\%$, $56.3\%$ of its $+2.21$ gain in slots $8$--$15$) and reverses draft-temperature warming ($T_d:0\to 0.6$) across five folds from $-0.055\pm 0.031$ (uncoupled) to $+0.097\pm 0.046$ (interaction $+0.152\pm 0.053$, positive in $5/5$ folds).

\textbf{Boundary occupancy and $0$~GB co-evolution ($\bar{\kappa}_\theta$).}
On Stage~1 Qwen4 ($n=320$, Figure~\ref{fig:learning_curves}a), periodic stride-16 ($5.168$ kept/blk) and uniform off-lattice boundaries ($5.170$) match closely, whereas $156{,}477$ live renewal rounds raise hard-round share ($\kappa\le 2$: $23.9\%\to 31.7\%$) and lower realized progress $-18.6\%$ to $\bar{\kappa}_\theta=4.209$ kept/rd, confirming Proposition~\ref{prop:renewal}. Prompt-only RAM co-evolution ($0$~GB disk, Figure~\ref{fig:learning_curves}b) cold-starts Stage~1 in $3.12$ GPU-h (Qwen3.6) and $5.06$ GPU-h (4K Qwen4), reaching $7.138\pm 0.204$ kept/blk at 1M context in $13.75$ wall-hours versus $7.220$ offline.

\subsection{The Backbone Sets the Break-Even Price}
\label{sec:exp_systems}

\begin{figure*}[t]
  \centering
  \includegraphics[width=0.72\textwidth]{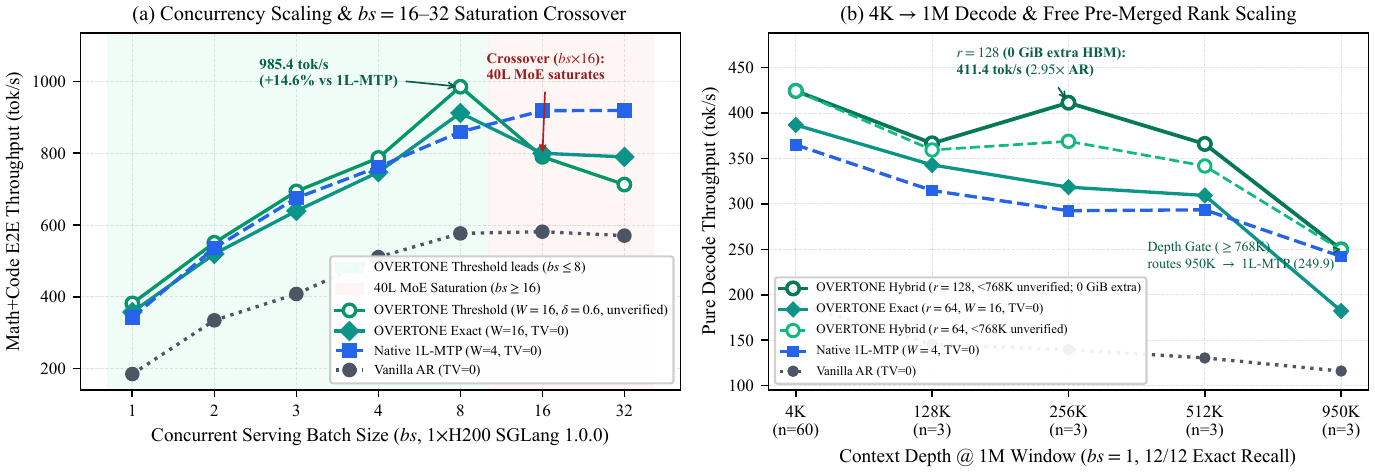}
  \caption{\textbf{Single-H200 serving regimes on Qwen4-35B-A3B.}
  Filled: Exact ($\mathrm{TV}=0$); open: Threshold ($\delta=0.6$).
  \textbf{(a)} 60-prompt math/code E2E envelope: Threshold \textsc{Overtone} leads across $c=1\dots 8$ ($381.8\to 985.4$~tok/s) and Exact \textsc{Overtone} leads at $c=1,8$ ($357.7, 912.3$~tok/s; nearly tying 1L-MTP at $c=2,4$), while 4-token 1L-MTP overtakes once 16-slot MoE tiles saturate at $c\ge 16$.
  \textbf{(b)} Pure-decode throughput across 4K--950K ($n=60$ at 4K, $n=3$ at $\ge 128$K, $12/12$ needle recall; hybrid curves route $<768$K to \textsc{Overtone} and $\ge 768$K to 1L-MTP, showing zero-HBM pre-merged rank scaling $r{:}\,64\to 128$ up to $411.4$~tok/s at 256K).}
  \label{fig:regime_map}
\end{figure*}
\begin{table*}[t]
\centering
\caption{Matched-horizon serving throughput by client concurrency.}
\label{tab:serving_pareto}
\footnotesize\setlength{\tabcolsep}{4pt}
{\renewcommand{\arraystretch}{0.94}
\resizebox{\textwidth}{!}{%
\begin{tabular}{@{}lccccccc@{}}
\toprule
System / Serving Arm & Kept/rd & $c{=}1$ & $c{=}2$ & $c{=}4$ & $c{=}8$ & $c{=}16$ & $c{=}32$ \\
\midrule
\multicolumn{8}{@{}l}{\textbf{A. Archived Qwen4-35B-A3B concurrency envelope (Math+Code E2E tok/s [speedup vs.\ AR], $T{=}0$, $1\times$H200)}} \\
Base AR & -- & 184.9 & 334.6 & 510.7 & 576.8 & 581.6 & 570.6 \\
Native MTP-3 & 2.47 & 342.7 [1.85$\times$] & 536.1 [1.60$\times$] & 761.9 [1.49$\times$] & 859.8 [1.49$\times$] & 918.7 [1.58$\times$] & 919.6 [1.61$\times$] \\
\textsc{Overtone} Exact & 4.27 & 357.7 [1.93$\times$] & 519.8 [1.55$\times$] & 747.4 [1.46$\times$] & 912.3 [1.58$\times$] & 800.2 [1.38$\times$] & 789.9 [1.38$\times$] \\
\textsc{Overtone} Threshold & 4.85 & 381.8 [2.06$\times$] & 550.8 [1.65$\times$] & 787.0 [1.54$\times$] & 985.4 [1.71$\times$] & 790.3 [1.36$\times$] & 712.9 [1.25$\times$] \\
\midrule
\multicolumn{8}{@{}l}{\textbf{B. Upgraded Qwen4-35B-A3B paired two-stage paradigm A/B ($n{=}64$, 512-token cap, $c\in\{1,8,16\}$, $T{=}0.6$, $\mathrm{TV}{=}0$)}} \\
Offline 2-Stage & 4.20 & 218.3 & -- & -- & 726.6 & 979.0 & -- \\
Prompt-Only 2-Stage (0~GB disk) & 3.85 & 177.5 & -- & -- & 693.7 & 943.3 & -- \\
\midrule
\multicolumn{8}{@{}l}{\textbf{C. Upgraded Qwen3.6 / Clover-35B matched-horizon speed benchmark (120 prompts, 2,048-token cap, $1\times$H200)}} \\
Qwen3.6 Base AR & -- & 221.3 & 416.5 & 681.2 & 1042.4 & 1554.6 & 2245.8 \\
Qwen3.6 + \textsc{Overtone} (BF16, fixed $B{=}16$) & 3.43 & \shortstack{116.6 [0.53$\times$]\\{\scriptsize[0.52,0.54]}} & \shortstack{201.8 [0.48$\times$]\\{\scriptsize[0.47,0.50]}} & \shortstack{336.8 [0.49$\times$]\\{\scriptsize[0.48,0.51]}} & \shortstack{551.9 [0.53$\times$]\\{\scriptsize[0.52,0.54]}} & \shortstack{784.8 [0.50$\times$]\\{\scriptsize[0.49,0.52]}} & \shortstack{1098.5 [0.49$\times$]\\{\scriptsize[0.47,0.51]}} \\
\quad + Adaptive $B(c)\in\{16,8,4\}$ & 3.43 & \shortstack{116.6 [0.53$\times$]\\{\scriptsize[0.52,0.54]}} & \shortstack{201.8 [0.48$\times$]\\{\scriptsize[0.47,0.50]}} & \shortstack{336.8 [0.49$\times$]\\{\scriptsize[0.48,0.51]}} & \shortstack{632.4 [0.61$\times$]\\{\scriptsize[0.59,0.62]}} & \shortstack{966.3 [0.62$\times$]\\{\scriptsize[0.60,0.64]}} & \shortstack{1412.2 [0.63$\times$]\\{\scriptsize[0.61,0.65]}} \\
\qquad + FP8 Dense-Shadow ($1.35$~GiB, BF16 verify) & 3.43 & \shortstack{126.4 [0.57$\times$]\\{\scriptsize[0.56,0.58]}} & \shortstack{214.6 [0.52$\times$]\\{\scriptsize[0.50,0.53]}} & \shortstack{359.4 [0.53$\times$]\\{\scriptsize[0.51,0.54]}} & \shortstack{673.4 [0.65$\times$]\\{\scriptsize[0.63,0.66]}} & \shortstack{1017.4 [0.65$\times$]\\{\scriptsize[0.63,0.68]}} & \shortstack{1472.2 [0.66$\times$]\\{\scriptsize[0.64,0.67]}} \\
Stock Clover-35B (100\% backbone, fixed $B{=}16$, $\mathrm{TV}_{\mathrm{self}}{=}0$) & 3.87 & \shortstack{146.0 [0.66$\times$]\\{\scriptsize[0.64,0.68]}} & \shortstack{250.9 [0.60$\times$]\\{\scriptsize[0.59,0.62]}} & \shortstack{406.2 [0.60$\times$]\\{\scriptsize[0.58,0.62]}} & \shortstack{641.4 [0.62$\times$]\\{\scriptsize[0.59,0.64]}} & \shortstack{930.7 [0.60$\times$]\\{\scriptsize[0.58,0.62]}} & \shortstack{1295.9 [0.58$\times$]\\{\scriptsize[0.56,0.60]}} \\
\quad + Adaptive $B(c)\in\{16,8,4\}$ ($\mathrm{TV}_{\mathrm{self}}{=}0$) & 3.87 & \shortstack{146.0 [0.66$\times$]\\{\scriptsize[0.64,0.68]}} & \shortstack{250.9 [0.60$\times$]\\{\scriptsize[0.59,0.62]}} & \shortstack{406.2 [0.60$\times$]\\{\scriptsize[0.58,0.62]}} & \shortstack{700.7 [0.67$\times$]\\{\scriptsize[0.65,0.69]}} & \shortstack{1045.6 [0.67$\times$]\\{\scriptsize[0.64,0.71]}} & \shortstack{1438.4 [0.64$\times$]\\{\scriptsize[0.61,0.67]}} \\
Stock Clover-35B (adaptive $B(c)$, $\delta{=}0.6$, $T{=}0.6$)$^\ddagger$ & 5.23 & \shortstack{200.6 [0.91$\times$]\\{\scriptsize[0.88,0.93]}} & \shortstack{334.4 [0.80$\times$]\\{\scriptsize[0.78,0.82]}} & \shortstack{557.2 [0.82$\times$]\\{\scriptsize[0.80,0.84]}} & \shortstack{908.3 [0.87$\times$]\\{\scriptsize[0.85,0.90]}} & \shortstack{1349.1 [0.87$\times$]\\{\scriptsize[0.83,0.90]}} & \shortstack{1699.9 [0.76$\times$]\\{\scriptsize[0.73,0.78]}} \\
Stock Clover-35B (adaptive $B(c)$, $\delta{=}0.6$, $T{=}0$ official)$^\ddagger$ & 5.21 & \shortstack{201.8 [0.91$\times$]\\{\scriptsize[0.89,0.93]}} & \shortstack{338.5 [0.81$\times$]\\{\scriptsize[0.79,0.83]}} & \shortstack{559.0 [0.82$\times$]\\{\scriptsize[0.80,0.84]}} & \shortstack{908.7 [0.87$\times$]\\{\scriptsize[0.85,0.90]}} & \shortstack{1366.4 [0.88$\times$]\\{\scriptsize[0.84,0.92]}} & \shortstack{1697.8 [0.76$\times$]\\{\scriptsize[0.73,0.78]}} \\
\midrule
\multicolumn{8}{@{}l}{\textbf{D. In-backbone skipped-layer grafting and block-shared Top-8 routing controls (120 prompts, $T{=}0.6$, $\mathrm{TV}{=}0$, $1\times$H200)}} \\
Qwen4 Base AR (512-token cap) & -- & 171.2 & -- & -- & 869.7 & 1326.3 & -- \\
Qwen4 + \textsc{Overtone} 40L (Coreset $0.92/12$, $96.0$M) & 3.80 ($\rho_{\mathrm{dec}}{=}1.00$) & \shortstack{198.9 [1.16$\times$]\\{\scriptsize[1.10,1.24]}} & -- & -- & \shortstack{709.6 [0.82$\times$]\\{\scriptsize[0.79,0.85]}} & \shortstack{926.7 [0.70$\times$]\\{\scriptsize[0.67,0.73]}} & -- \\
Qwen4 + \textsc{Overtone} 40L (Block-Shared Top-8, $96.0$M) & 3.56 ($\rho_{\mathrm{dec}}{=}1.03$) & \shortstack{185.1 [1.08$\times$]\\{\scriptsize[1.02,1.15]}} & -- & -- & \shortstack{681.1 [0.78$\times$]\\{\scriptsize[0.76,0.81]}} & \shortstack{906.8 [0.68$\times$]\\{\scriptsize[0.65,0.72]}} & -- \\
Qwen4 + In-Backbone Top-4L Graft + GRU ($21.0$M, skip L0--35) & 2.30 ($\rho_{\mathrm{dec}}{=}0.31$) & \shortstack{179.6 [1.05$\times$]\\{\scriptsize[0.99,1.11]}} & -- & -- & \shortstack{627.3 [0.72$\times$]\\{\scriptsize[0.70,0.74]}} & \shortstack{835.5 [0.63$\times$]\\{\scriptsize[0.61,0.66]}} & -- \\
Qwen3.6 + \textsc{Overtone} (Block-Shared Top-8, fixed $B{=}16$) & 3.27 ($\rho_{\mathrm{dec}}{=}1.59$) & \shortstack{123.8 [0.56$\times$]\\{\scriptsize[0.55,0.57]}} & -- & -- & \shortstack{574.5 [0.55$\times$]\\{\scriptsize[0.54,0.56]}} & \shortstack{821.9 [0.53$\times$]\\{\scriptsize[0.51,0.55]}} & \shortstack{1113.2 [0.50$\times$]\\{\scriptsize[0.48,0.52]}} \\
\quad + Adaptive $B(c)$ + FP8 Shadow (Block-Shared Top-8) & 3.26 ($\rho_{\mathrm{dec}}{=}1.30$) & \shortstack{135.9 [0.61$\times$]\\{\scriptsize[0.60,0.63]}} & -- & -- & \shortstack{725.5 [0.70$\times$]\\{\scriptsize[0.68,0.71]}} & \shortstack{1089.6 [0.70$\times$]\\{\scriptsize[0.68,0.72]}} & \shortstack{1569.0 [0.70$\times$]\\{\scriptsize[0.68,0.72]}} \\
\bottomrule
\end{tabular}}}
\par\smallskip\raggedright{\scriptsize Panel A averages repeats on the archived stack ($r=2$ at $c{=}2,4$; $r=1$ at $c{=}1,8,16,32$) with CUDA Graphs through $c{=}32$ ($c{=}1$ E2E $1.93\times$--$2.06\times$ vs.\ 4K--512K pure decode $2.04\times$--$2.64\times$). Kept/rd uses $c=1$ online renewal across Panels A--D. Panel C reports tok/s ($T{=}0.6, \mathrm{TV}{=}0$ unless noted); brackets show speedup ratios vs.\ Qwen3.6 Base AR and paired 95\% bootstrap intervals. Adaptive $B(c)$ uses $B(1,2,4){=}16$, $B(8,16){=}8$, and $B(32){=}4$ without retraining. FP8 dense draft shadows allocate $1.35$~GiB ($1.31$~GiB FP8 projections, $40.2$~MiB BF16 router gates, $2.5$~MiB scales) with exact BF16 verification. Panel~D trains an in-backbone top-4L LoRA graft (layers 36--39, $8.34$M Stage-1 + $12.63$M GRU, skipping lower backbone layers 0--35 without external verifier hidden injection; offline open-validation grid 2.69 Stage-1 $\to$ 3.96 Stage-2 kept/blk) and evaluates block-shared anchor Top-8 MoE draft routing \citep{molchanov2026solospec} on the identical 120-prompt exact verifier. $^\ddagger$ Heuristic Clover Eq.~17 entropy-threshold acceptance ($p(d)\ge 0.6\exp(-H)$, $\mathrm{TV}_{\mathrm{self}}>0$; fixed-$B{=}16$ reaches $200.6\to 1{,}677.1$~tok/s at $T{=}0.6$ and $201.8\to 1{,}700.1$~tok/s at $T{=}0$); Stock Clover-35B runs on the identical fused SGLang~1.0.0 stack and ships without MTP fallback weights.\par}\vspace{-3pt}
\end{table*}

\textbf{High break-even on Qwen3.6 vs.\ Stock Clover-35B.}
On memory-light Qwen3.6 ($221.3\to 2{,}245.8$~tok/s Base AR, Table~\ref{tab:serving_pareto}C), E2E break-even demands $\rho_{\mathrm{eff}}\approx 6.51$ tokens/rd on \textsc{Overtone} and $5.87$ on Stock Clover-35B (Appendix~\ref{app:mechanistic_audit}). Exact \textsc{Overtone} ($\bar{\kappa}_\theta=3.43$) and exact Clover ($\bar{\kappa}_\theta=3.87$) therefore both run at $0.48\times$--$0.67\times$ AR (and lossy Clover $\delta=0.6$, $\bar{\kappa}_\theta=5.21$ stops at $0.76\times$--$0.91\times$). Zero-retrain narrowing $B(c)\in\{16,8,4\}$ plus $1.35$~GiB FP8 shadows lift exact \textsc{Overtone} to $1{,}472.2$~tok/s at $c=32$, matching exact Clover-35B ($1{,}438.4$~tok/s; ratio $1.02$, 95\% CI $[0.99,1.06]$): rewriting $360\times$ more weights buys $+0.44$ exact tokens against a break-even bar near six.

\textbf{Crossover on sparse Qwen4 and structural controls.}
Qwen4's $38.15$~GiB $n$-gram PLE, 4:1 QSA, and four-stream hyper-connections raise per-token AR memory traffic, cutting $c=1$ break-even to $\rho_{\mathrm{eff}}\approx 2.21$--$3.45$. Exact \textsc{Overtone} ($\bar{\kappa}_\theta=4.27$) reaches $1.93\times$ AR at $c=1$ and $912.3$~tok/s at $c=8$ ($985.4$ threshold) before 1L-MTP overtakes at $c\ge 16$ (Table~\ref{tab:serving_pareto}A, Figure~\ref{fig:regime_map}a); $0$~GB prompt-only training retains $95.5\%$--$96.4\%$ of offline throughput at $c=8,16$ ($1.14\times$ and $1.27\times$ matched $c=1$ AR, Table~\ref{tab:serving_pareto}B). On continuous pure decode (Figure~\ref{fig:regime_map}b), exact rank-64 \textsc{Overtone} hits $386.9$ vs.\ $189.8$~tok/s at 4K ($2.04\times$ AR; $424.4$~tok/s, $2.24\times$ threshold) and $2.36\times / 2.28\times / 2.37\times$ AR at 128K/256K/512K while saving $209{,}408$ draft KV slots at 1M. Exploiting the rank invariance of~\eqref{eq:fp8_shadow_premerge}, doubling adapter capacity to $r=128$ ($178.6$M total, $0.51\%$; $0$~GB prompt-only wide-horizon Stage~1+2 reaching $7.50$ kept/rd on $B=16$ validation and $346.2$ vs.\ $341.8$~tok/s on 4K exact non-formatting decode, $58/60$ tie) adds $0.00$~GiB resident shadow HBM and $0.00$~ms inline latency while lifting 256K/512K hybrid acceptance from $6.83/6.47$ to $9.42/8.79$ kept/rd and pure decode to $411.4/366.0$~tok/s ($2.95\times / 2.80\times$ AR; $+40.6\% / +24.7\%$ over 1L-MTP), raising the 128K--950K mean from $275.0$ to $317.9$~tok/s ($2.49\times$ AR, $1.15\times$ 1L-MTP, $12/12$ recall; released default checkpoint). In Table~\ref{tab:serving_pareto}D's controlled fixed-$B=16$ ablation ($n=120$, short $512$-token cap with adaptive $B(c)$ narrowing disabled to hold block width constant across arms), skipping layers $0$--$35$ via an in-backbone top-4L graft ($21.0$M, no external hidden injection) cuts $\rho_{\mathrm{dec}}$ ($1.00\to 0.31$) but collapses $\bar{\kappa}_\theta$ ($3.80\to 2.30$, $0.88\times$--$0.90\times$ 40L, all 95\% CIs $<1$). Meanwhile, block-shared anchor Top-8 routing \citep{molchanov2026solospec} confirms~\eqref{eq:breakeven_law}: on cost-bound Qwen3.6 it cuts $\rho_{\mathrm{dec}}$ $13\%$--$21\%$ to lift throughput $+6.6\%$--$7.7\%$ to $1{,}569.0$~tok/s ($>1{,}438.4$ Clover-35B), whereas on sparse Qwen4 its $\bar{\kappa}_\theta$ loss ($3.80\to 3.56$) outweighs dispatch savings ($0.93\times$--$0.98\times$ Coreset).

\subsection{Zero-Retrain Transfer and Verification Cliff}
\label{sec:exp_transfer}

Mounting the unchanged proposal stream onto Qwen4-VL ($333$ vision tensors frozen) with draft-only 3D M-RoPE lifts visual acceptance $+15.2\%$ ($4.57\to 5.26$ kept/rd) and reaches $189.1$~tok/s ($1.48\times$ VLM AR); mounting onto group-128 W4A16 Qwen4 shrinks static backbone memory from $65.26$ to $18.97$~GiB while retaining $91.5\%$--$94.2\%$ of BF16 progress across $13{,}814$ blocks. Sweeping threshold $\delta\in\{0.0,0.3,0.6,0.9\}$ ($n=60$, $c=16$, $T=0$) trades exactness for $719.8\to 1{,}168.4$~tok/s ($76.7\%$--$83.3\%$ accuracy), whereas bypassing verification at $\delta=1.0$ collapses accuracy to $3.3\%$ ($96.7\%$ truncated; Appendix~\ref{app:mechanistic_audit}). Finally, bitwise post-\texttt{</think>} gating ($0.000$~ULP pre-gate invariance, $4.29\to 4.40$ kept/rd; Appendix~\ref{app:composition_details}) lifts strict formatting by $+1.25$~pp vs.\ our $+8.00$~pp gate, confirming \textsc{Overtone} accelerates a fixed target law rather than reshaping it.

\section{Related Work}
\label{sec:related}

\textbf{Speculative decoding, coupled heads, and online adaptation.}
Speculative sampling preserves target laws for any normalized proposal \citep{leviathan2023fast,chen2023accelerating}; we extend this guarantee via transactional hybrid rollback across recurrent GDN and compressed sparse-attention states. External drafters and shallow heads---Medusa, Hydra, EAGLE-1/2/3, and DFlash \citep{cai2024medusa,ankner2024hydra,li2024eagle,li2024eagle2,li2025eagle3,liang2025dflash}---achieve low draft cost $\rho_{\mathrm{dec}}$ on pure-attention models by feeding multi-layer verifier hidden states into dedicated attention-KV draft networks, whereas stateful hybrid backbones impose three constraints: (i) $30/40$ layers ($75\%$) in Qwen3.6/Qwen4 hold fast-weight GDN matrices and conv windows with no token KV cache (and Qwen4's $10$ attention layers use $4{:}1$ QSA plus $38.15$~GiB PLE), preventing standard KV side networks from reading committed state across $75\%$ of the model; (ii) even a single-layer native draft head (1L-MTP, Table~\ref{tab:serving_pareto}) adds $845$M parameters on Qwen3.6, caps its sparse window at $W=4$, and consumes $209{,}408$ gross KV slots at 1M context on Qwen4 ($1{,}674{,}624\to 1{,}465{,}216$ usable server slots), whereas \textsc{Overtone} allocates $0$ extra draft KV slots; and (iii) skipping lower layers inside the hybrid backbone (Top-4L graft, Table~\ref{tab:serving_pareto}D) collapses deep-slot survival below 40-layer \textsc{Overtone}. Unlike OSD \citep{liu2024osd}, one $\mathcal{O}(C+M'B)$ interleaved hybrid scan \citep{yang2024parallelizing,yang2025gateddeltanet} recovers exact committed teacher targets without post-rejection draft contamination.

\textbf{Block, dual-stream, and self-speculative diffusion.}
Discrete and block diffusion models (SEDD, MDLM, LLaDA, Dream, BD3-LMs \citep{lou2024sedd,sahoo2024mdlm,nie2025llada,ye2025dream,arriola2025bd3lm}) and dual-stream backbones (TiDAR, NLD, Clover-35B \citep{liu2025tidar,fu2026nld,clover2026preview}) couple parallel denoising with causal context, but full-weight post-training shifts target capabilities alongside proposals. Frozen-backbone self-speculators include Orthrus ($16\%$ weights on $\le 8$B dense) \citep{nguyen2026orthrus}, Uno ($349$M LoRA over $14.7$B tokens on 8B) \citep{sahoo2026uno}, and concurrent SoloSpec \citep{molchanov2026solospec} (offline rank-512 SVD-LoRA, block-shared Top-8 routing, and 2-gram tree verification on single-request GB300 workloads; 260M Qwen3.6 weights unreleased and Qwen4 PLE/QSA uncovered at submission). Testing block-shared Top-8 on our matched H200 verifier (\S\ref{sec:exp_systems}) shows complementary regimes: Top-8 boosts cost-bound Qwen3.6 $+6.6\%$--$7.7\%$, while \textsc{Overtone}'s single chain, coreset pruning, and $0$~GB renewal avoid tree masks, preserve Qwen4 progress, scale via $B(c)$ to $c=32$, and transfer zero-shot to VLM and W4A16 parents.

\section{Scope, Research Agenda, and Conclusion}
\label{sec:limitations}

\textbf{Scope and boundaries.}
Exact verification gives $\mathrm{TV}=0$ in exact arithmetic, while BF16 batch ties are audited empirically and $\delta>0$ offers no distributional bound ($\delta=0.9\to 1.0$ drops accuracy $83.3\%\to 3.3\%$, confirming \textsc{Overtone} is a verified proposer rather than a standalone generator). Qwen4's four-rung control isolates token conditioning from equal-capacity recalibration, while Qwen3.6's $+2.21$ reflects the full sampler; Clover-35B shifts target law alongside weights; matched Top-8 isolates SoloSpec's routing rather than its unreleased 260M tree drafter; cross-generation contrasts remain observational; renewal uses stop-gradient boundaries; and $c\ge 2$ agent serving plus live Qwen4 BFCL retests remain future work.

\textbf{Conclusion.}
A block-diffusion stream need not rewrite a foundation model. Clamped to a frozen parent by exact verification, the target law stays fixed while mechanisms are priced in kept tokens versus AR steps: a $12.6$M recurrent chain buys $\sim\!2$ tokens/block in $0.95$~ms (vs.\ $+0.35$ for a second 40L pass; Appendix~\ref{app:mechanistic_audit}), renewal reshapes supervision boundaries, and backbone cost governs speedup---letting block-diffusion co-evolve with each AR parent.

\clearpage
{\raggedright
\bibliographystyle{plainnat}
\bibliography{references}\par}

\clearpage
\onecolumn
\appendix
\section{Controlled Interventions Index and Module Identifier Map}
\label{app:interventions}

To keep the main manuscript free of internal engineering tags while maintaining an unambiguous bridge to our released weights, verification harnesses, and archived evaluation tables, Table~\ref{tab:codename_map} maps the descriptive terminology used in \S\ref{sec:intro}--\S\ref{sec:limitations} to the module and experiment identifiers appearing in our codebase and appendix ledgers. Table~\ref{tab:seven_interventions} indexes the seven controlled experimental interventions across fixed-target preservation, intra-block coupling, endogenous renewal, backbone cost pricing, and zero-retrain transfer.

\begin{table}[!htbp]
\centering\footnotesize
\caption{\textbf{Terminology and artifact identifier map.} Main-body sections refer to each mechanism by its functional role; released weight shards and archived appendix tables retain the corresponding module identifiers.}
\label{tab:codename_map}
\setlength{\tabcolsep}{6pt}
\resizebox{\textwidth}{!}{%
\begin{tabular}{@{}lll@{}}
\toprule
Main-Body Scientific Term & Artifact / Appendix Tag & Role and Parameter Footprint (35B MoE) \\
\midrule
40L bidirectional adapter & \texttt{OVERTONE-M1} (\texttt{M1}) & Read-only rank-64 dual-stream graft ($83.40$M; $1.35$~GiB FP8 shadow) \\
Recurrent block sampler & \texttt{OVERTONE-M2} (\texttt{M2}) & Single-chain $d{=}1024$ GRU over top-$K$ candidates ($12.63$M; $0.95$~ms) \\
Post-reasoning target gate & \texttt{OVERTONE-M3} (\texttt{M3}) & Exploratory rank-16 post-\texttt{</think>} target adapter ($0.000$~ULP pre-gate) \\
Survival-weighted distribution matching & \texttt{LoopD-TVD} & Stage~1 prefix-survival-weighted $L_1 + \mathrm{KL} + \mathrm{CE}$ adapter objective \\
Prefix-survival optimization & \texttt{cd1-ELPO} & Stage~2 division-free cumulative log-survival sampler objective \\
Local evaluation arms & \texttt{Local Arm 1 / Arm 3} & Native frozen parent AR ($W_0$) vs.\ exact verified \textsc{Overtone} ($\mathrm{TV}=0$) \\
\bottomrule
\end{tabular}}
\end{table}

\begin{table}[!htbp]
\centering\footnotesize
\caption{\textbf{Index of the seven controlled interventions across consecutive 35B hybrid backbones.}}
\label{tab:seven_interventions}
\setlength{\tabcolsep}{4.5pt}
\resizebox{\textwidth}{!}{%
\begin{tabular}{@{}llll@{}}
\toprule
Controlled Intervention & Clamped Variable(s) & Varied Mechanism & Primary Section \& Headline Outcome \\
\midrule
1.\ Cross-generation target preservation & Frozen $W_0$, exact verifier & Qwen3.6 \& Qwen4 + \textsc{Overtone} vs.\ AR & \S\ref{sec:exp_qwen36}, Table~\ref{tab:main_preservation}: $\pm 2.5$~pp macro TOST ($p\le 0.001$) \\
2.\ Four-rung coupling attribution & Frozen Qwen4 Stage~1 shards & $0 \to$ token-blind $\to$ 1st-order $\to$ GRU & \S\ref{sec:exp_ablations}, Table~\ref{tab:main_coupling_ladder}: $70.7\%$--$100\%$ from token conditioning \\
3.\ Endogenous renewal vs.\ stride grid & Identical proposal checkpoint & Stride-$16$ grid vs.\ live rejection renewal & \S\ref{sec:renewal_packing}, \S\ref{sec:exp_ablations}, Fig.~\ref{fig:learning_curves}a: $-18.6\%$ live progress shift \\
4.\ Zero-disk prompt-only co-evolution & Frozen parent, $0$~GB rollouts & Online RAM renewal vs.\ offline corpus & \S\ref{sec:stability_controls}, \S\ref{sec:exp_ablations}, Fig.~\ref{fig:learning_curves}b: $7.14$ vs.\ $7.22$ kept/blk \\
5.\ Backbone cost \& routing pricing & Identical $1\times$H200 SGLang~1.0 & Qwen3.6/Clover vs.\ Qwen4; Top-4L; Top-8 & \S\ref{sec:exp_systems}, Table~\ref{tab:serving_pareto}: $2.04\times$ Qwen4 decode; Top-8 crossover \\
6.\ Multimodal \& 4-bit parent transfer & Zero proposal retraining & Qwen4-VL 3D M-RoPE; W4A16 parent & \S\ref{sec:exp_transfer}: $1.48\times$ VLM AR; $91.5\%$--$94.2\%$ W4A16 retention \\
7.\ Verification cliff \& target gating & Same $96$M proposal weights & $\delta\in[0,1]$ tolerance; post-\texttt{</think>} gate & \S\ref{sec:exp_transfer}, App.~\ref{app:composition_details}: $\delta{=}1$ $3.3\%$ cliff; $+1.25$~pp gate \\
\bottomrule
\end{tabular}}
\end{table}

\section{Mathematical Proofs and Precision-Asymmetric Exactness}
\label{app:proofs}

\subsection{Proof of Proposition~\ref{prop:exactness} and Precision-Asymmetric Exactness}
\label{app:proof_p1}

\begin{proof}[Proof of Proposition~\ref{prop:exactness}]
Fix prompt $q = x_{0:P-1}$ ($P \ge 1$) and effective frozen backbone parameters $W_s$. For each layer $\ell \in \{0, \dots, L_{\text{layers}}-1\}$, let the causal Clean-Stream prefix state after processing committed tokens $x_{0:t}$ be the deterministic tuple
\begin{equation}
  \mathcal{S}(x_{0:t}) \;=\; \Bigl(\bigl\{S_t^{(\ell)},\, C_t^{(\ell)}\bigr\}_{\ell \in \mathcal{L}_{\text{GDN}}},\; \bigl\{\mathrm{KV}_t^{(\ell)},\, \mathrm{Comp}_t^{(\ell)},\, \mathrm{Ring}_t^{(\ell)}\bigr\}_{\ell \in \mathcal{L}_{\text{Attn}}},\; \Pi_t,\, s_t\Bigr),
\end{equation}
where $S_t^{(\ell)} \in \mathbb{R}^{H \times d_v \times d_k}$ obeys the Gated-DeltaNet recurrence~\eqref{eq:gdn_recurrence}, $C_t^{(\ell)} = (u_{t-w+1}^{(\ell)}, \dots, u_t^{(\ell)})$ stores the exact last $w=4$ causal pre-convolution inputs (zero-padded for indices $<0$), $\mathrm{KV}_t^{(\ell)}$ stores uncompressed KV entries $0 \dots t$ (covering full-attention layers on Qwen3.6 and QSA layers on Qwen4), $\mathrm{Comp}_t^{(\ell)}$ and $\mathrm{Ring}_t^{(\ell)}$ (empty on full-attention Qwen3.6) store $\lfloor (t+1)/r_c \rfloor$ finalized $r_c{:}1$ ($r_c=4$) QSA compressed keys covering tokens $0 \dots r_c\lfloor(t+1)/r_c\rfloor - 1$ and the $(t+1) \bmod r_c$ uncompressed sub-page tail layer inputs $x^{(\ell)}_{r_c\lfloor(t+1)/r_c\rfloor : t}$ with their rotary coordinates, $\Pi_t$ records token-frequency counts for presence/repetition penalties, and $s_t\in\{0,1\}$ is the committed \texttt{M3} post-\texttt{</think>} latch.

We proceed by induction on verification round $m \ge 0$ anchored at renewal boundary $b_m \ge P$ (with $x_{0:b_m}$ committed and resident pre-anchor state equal to $\mathcal{S}(x_{0:b_m - 1})$).
\emph{Base case ($m = 0$):} Prefilling $x_{0:P-1}$ executes the pure Clean Stream with zero noisy tokens, producing $\mathcal{S}(x_{0:P-1})$ and emitting first response anchor $x_P$ from $P(\cdot \mid x_{0:P-1}; W_s)$, establishing the invariant at $b_0 = P$.

\emph{Inductive step ($m \to m+1$):} Assume at the start of round $m$ that committed tokens $x_{0:b_m}$ follow the Clean-AR law and resident pre-anchor state equals $\mathcal{S}(x_{0:b_m - 1})$.
\begin{enumerate}[leftmargin=1.5em,topsep=2pt,itemsep=2pt]
  \item \emph{Zero-Writeback Draft Phase \& Packed vs.\ Live Reconciliation:} In both standalone live drafting and interleaved renewal packing under the interleaved schedule, Clean history up to $b_m - 1$ provides state $\mathcal{S}(x_{0:b_m - 1})$, while noisy slot $0$ carries the committed anchor token $x_{b_m}$ and noisy slots $1 \dots B-1$ carry mask/self-draft tokens. Because all $B$ slots of the noisy block carry GDN write gates $(k^{\text{noisy}}_j, v^{\text{noisy}}_j, \gamma^{\text{noisy}}_j, \beta^{\text{noisy}}_j) = (0, 0, 0, 0)$ (while intra-block attention and the right-looking convolution propagate anchor $x_{b_m}$ across slots $1 \dots B-1$), substituting $(k,v,\gamma,\beta)=(0,0,0,0)$ into~\eqref{eq:gdn_recurrence} yields
  \begin{equation}
    S_{\text{post-noisy}}^{(\ell)} \;=\; e^{0} S_{b_m - 1}^{(\ell)}\bigl(I - 0 \cdot 0 \cdot 0^\top\bigr) + 0 \cdot 0 \cdot 0^\top \;=\; S_{b_m - 1}^{(\ell)},
  \end{equation}
  noisy convolutions read $C_{b_m-1}^{(\ell)}$ into private transient buffers without writing back, and noisy keys are never written into $\mathrm{KV}^{(\ell)}$, $\mathrm{Comp}^{(\ell)}$, or $\mathrm{Ring}^{(\ell)}$. Moreover, the pre-merged shadows occupy disjoint HBM storage with no runtime hooks, leaving $W_s$ and $\mathcal{S}(x_{0:b_m - 1})$ untouched.
  \item \emph{Causal Clean Verification Phase:} Given draft proposal $\hat{y}_{1:B-1}$, the Clean Stream evaluates the $B$-token sequence $(x_{b_m}, \hat{y}_1, \dots, \hat{y}_{B-1})$ from $\mathcal{S}(x_{0:b_m - 1})$ under strict causal masking, staging intermediate GDN matrices $\tilde{S}_{b_m + j}^{(\ell)}$, conv windows $\tilde{C}_{b_m + j}^{(\ell)}$, and QSA entries for $j \in \{0, \dots, B-1\}$. By causality, at every offset $j$, $\tilde{\mathcal{S}}_{b_m + j} = \mathcal{S}(x_{0:b_m}, \hat{y}_{1:j})$ and $p_{\text{clean}, j+1} = P(\cdot \mid x_{0:b_m}, \hat{y}_{1:j}; W_s)$.
  \item \emph{Greedy Parity ($\delta = 0$):} Let $K_m \in \{0, \dots, B-1\}$ be the longest prefix where $\hat{y}_i = \arg\max_v P(v \mid x_{0:b_m}, \hat{y}_{1:i-1}; W_s)$ under deterministic tie-breaking (smallest token ID). Inductively, $\hat{y}_i = x_{b_m + i}^{\text{AR}}$ for $1 \le i \le K_m$, and the Clean-AR selection $x_{b_m + K_m + 1}$ at offset $K_m$ equals $x_{b_m + K_m + 1}^{\text{AR}}$.
  \item \emph{Top-$K_d$ sparse-proposal Leviathan--Chen maximal coupling.}
  Conditional on reaching slot $j$ with committed prefix $x_{0:b_m+j-1}$, let $p_j$ be the full target conditional with the current penalty history and $r_j$ the actual normalized top-$K_d$ draft conditional on that prefix. Write $Z_j=1-\sum_u\min(p_j(u),r_j(u))=\sum_u[p_j(u)-r_j(u)]_+$. The accepted contribution is zero wherever $r_j(v)=0$, so no division by zero is needed. For $Z_j>0$ the output satisfies
  \begin{align*}
  \mathbb P(X_{b_m+j}=v\mid x_{0:b_m+j-1},\text{slot reached})
  &= r_j(v)\min\!\left(1,\frac{p_j(v)}{r_j(v)}\right)
   + Z_j\frac{[p_j(v)-r_j(v)]_+}{\sum_u[p_j(u)-r_j(u)]_+}\\
  &=\min(p_j(v),r_j(v))+[p_j(v)-r_j(v)]_+\\
  &=p_j(v).
  \end{align*}
  If $Z_j=0$, the two conditionals coincide and every proposal passes. For $r_j(v)=\mathbb I[v=d_j]$ (obtained in the $T_d\to 0$ limit whenever the draft mode is unique or broken by a fixed tie-order), acceptance has probability $p_j(d_j)$ and any rejection draws from $p_j$ conditioned on $v\ne d_j$. After $B-1$ acceptances the bonus is drawn from $p_B$. If an EOS token or horizon cap $L_{\max}$ occurs within the committed step, decoding halts immediately at that first terminal position, matching sequential Clean-AR stopping. Each possible round history therefore gives the same next-token law at a given committed prefix. Marginalizing over histories and applying the chain rule proves equality of sequence laws.
  \item \emph{Transactional Hybrid State Commit (Including QSA Page-Boundary Crossings):} Let $t' = b_m + K_m$. Because all accepted tokens satisfy $\hat{y}_{1:K_m} = x_{b_m+1:t'}$, committing staged GDN state $\tilde{S}_{t'}^{(\ell)}$, width-$4$ conv window $\tilde{C}_{t'}^{(\ell)} = (u_{t'-3}^{(\ell)}, \dots, u_{t'}^{(\ell)})$, penalty counts $\tilde{\Pi}_{t'}$, and post-\texttt{</think>} latch $\tilde{s}_{t'}$ recovers $(S_{t'}^{(\ell)}, C_{t'}^{(\ell)}, \Pi_{t'}, s_{t'})$ exactly. For QSA ($r_c = 4$), even if the $B$-token speculative verify pass crossed one or more $4$-token page boundaries beyond $t'$, rolling back the finalized compressed page counter to $N_{\text{pages}}' = \lfloor (t' + 1)/4 \rfloor$ retains strictly fully committed pages $0 \dots N_{\text{pages}}' - 1$, while restoring the sub-page ring buffer $\mathrm{Ring}_{t'}^{(\ell)}$ of length $(t' + 1) \bmod 4$ from staged causal layer inputs at committed indices $4 N_{\text{pages}}' \dots t'$ and truncating $\mathrm{KV}^{(\ell)}$ to $0 \dots t'$ recovers $(\mathrm{KV}_{t'}^{(\ell)}, \mathrm{Comp}_{t'}^{(\ell)}, \mathrm{Ring}_{t'}^{(\ell)})$ identically. Thus the committed state equals $\mathcal{S}(x_{0:b_{m+1}-1})$ for $b_{m+1} = t' + 1 = b_m + K_m + 1$. \qedhere
\end{enumerate}
\end{proof}

\begin{corollary}[Precision-asymmetric proposal exactness]
\label{cor:fp8_exactness}
Suppose the proposal stream executes pre-merged per-channel FP8 (E4M3) dense shadows~\eqref{eq:fp8_shadow_premerge} and cumulative-probability MoE coreset pruning while the causal verification stream evaluates $p_j$ in native BF16 over $W_s$ under the zero-writeback and transactional rollback invariants of Proposition~\ref{prop:exactness}. So long as each slot proposal conditional $r_j(\cdot \mid x_{0:b_m+j-1})$ used in the acceptance ratio $\min\{1,p_j(v)/r_j(v)\}$ and residual draw $[p_j-r_j]_+$ is the normalized distribution from which $\hat{y}_j$ was drawn, reduced proposal precision and draft expert pruning alter $\bar{\kappa}_\theta$ and $\rho_{\mathrm{dec}}$ without altering the emitted sequence law in exact arithmetic ($\mathrm{TV}(P_{\mathrm{emit}},P_{W_s})=0$).
\end{corollary}

\begin{proof}
Step~(4) of the proof of Proposition~\ref{prop:exactness} holds for any normalized conditional probability vector $r_j$ measurable with respect to committed prefix $x_{0:b_m}$ and accepted intra-block tokens $\hat{y}_{1:j-1}$. Quantizing the disjoint draft shadow matrices $W_{\text{draft}}^{\text{fp8}}$ or pruning draft-slot expert dispatches modifies only the mapping $(x_{0:b_m},\hat{y}_{1:j-1})\mapsto r_j$ while leaving $W_s$, $\mathcal{S}(x_{0:b_m-1})$, and $p_j$ untouched.
\end{proof}

\paragraph{Finite-state Markov enumeration and isolated sampler numerical audit.}
We verified the sparse top-$K_d$ maximal-coupling kernel by exhaustive trajectory enumeration on a synthetic seven-symbol context-dependent Markov target ($B=4$, $K_d=3$, multi-round horizon): the deployed acceptance-and-residual kernel achieved peak sequence total variation $8.67\times 10^{-19}$ (IEEE-754 FP64 machine precision) while catching $4/4$ planted acceptance, penalty-advance, and residual-normalization faults ($\mathrm{TV}\ge 1.4\times 10^{-2}$). Independently, auditing the CUDA-Graph-captured recurrent block sampler~\eqref{eq:gru_step} against a reference FP64 PyTorch unroll confirmed worst-case pre-softmax logit deviation $\le 0.7293$~ULP across all $15$ coupled slots.

\subsection{Proof of Proposition~\ref{prop:survival} and Logged Teacher-Path Identity}
\label{app:proof_p2}

On logged teacher trajectories $y_{1:B-1}\sim p_T(\cdot\mid x_{\le b_m})$, expected single-round verifier progress satisfies the variance-free importance identity
\begin{equation}
  \mathbb{E}[\kappa \mid x_{\le b_m}] \;=\; 1 + \mathbb{E}_{y\sim p_T}\!\left[\sum_{k=1}^{B-1}\prod_{j=1}^{k}\min\!\left(1,\;\frac{r_j(y_j\mid y_{<j})}{p_T(y_j\mid y_{<j})}\right)\right].
  \label{eq:teacher_path_acceptance}
\end{equation}

\begin{proof}[Proof of Proposition~\ref{prop:survival} and Identity~\eqref{eq:teacher_path_acceptance}]
Fix committed prefix $x_{\le b_m}$. Consider sequential speculative verification over slots $j \in \{1, \dots, B-1\}$ where at slot $j$, conditioned on accepted prefix $y_{1:j-1}$ (which determines target conditional $p_j(\cdot) = P(\cdot \mid x_{\le b_m}, y_{1:j-1}; W_s)$ and draft proposal $q_j(\cdot) = Q_\theta(\cdot \mid x_{\le b_m}, y_{1:j-1}; W_s)$), a candidate $\hat{Y}_j \sim q_j$ is accepted (event $A_j = 1$) with probability $\min(1, p_j(\hat{Y}_j)/q_j(\hat{Y}_j))$. Summing over $\hat{Y}_j = v \in \mathcal{V}$ gives the joint probability of survival and emitting $v$ at slot $j$:
\begin{equation}
  \mathbb{P}(A_j = 1, Y_j = v \mid x_{\le b_m}, y_{1:j-1}, A_{1:j-1}=1) \;=\; q_j(v)\min\!\Bigl(1, \frac{p_j(v)}{q_j(v)}\Bigr) \;=\; \min\!\bigl(p_j(v),\, q_j(v)\bigr),
\end{equation}
with the convention $q_j(v)\min(1, p_j(v)/q_j(v)) := 0 = \min(p_j(v), q_j(v))$ whenever $q_j(v)=0$. Summing over $v \in \mathcal{V}$ yields the conditional slot acceptance probability $\alpha_j(y_{1:j-1}) = \sum_v \min(p_j(v), q_j(v)) = 1 - \frac{1}{2}\|p_j - q_j\|_1 = 1 - \mathrm{TV}_j \in [0, 1]$. Define the normalized overlap transition kernel $\bar{p}_i(v \mid y_{1:i-1}) = \min(p_i(v), q_i(v)) / \alpha_i(y_{1:i-1})$ whenever $\alpha_i(y_{1:i-1}) > 0$, and an arbitrary probability vector (e.g., uniform over $\mathcal{V}$) whenever $\alpha_i(y_{1:i-1}) = 0$. Note that in both cases ($\alpha_i > 0$ and $\alpha_i = 0$), $\min(p_i(v), q_i(v)) = \alpha_i(y_{1:i-1})\,\bar{p}_i(v \mid y_{1:i-1})$ holds identically for every $v \in \mathcal{V}$ (since $\alpha_i = 0 \implies \min(p_i(v), q_i(v)) = 0$ for all $v$). Therefore, for every $j \in \{1, \dots, B-1\}$:
\begin{align}
  \mathbb{P}(K \ge j \mid x_{\le b_m})
  &\;=\; \sum_{y_1 \in \mathcal{V}} \dots \sum_{y_j \in \mathcal{V}} \prod_{i=1}^{j} \min\!\bigl(p_i(y_i),\, q_i(y_i)\bigr) \nonumber\\
  &\;=\; \sum_{y_1 \in \mathcal{V}} \dots \sum_{y_j \in \mathcal{V}} \Biggl(\prod_{i=1}^{j} \alpha_i(y_{1:i-1})\Biggr) \prod_{i=1}^{j} \bar{p}_i(y_i \mid y_{1:i-1})
   \;=\; \mathbb{E}_{\bar{p}}\!\left[\prod_{i=1}^{j} \bigl(1 - \mathrm{TV}_i\bigr)\right].
\end{align}
For the deployed sparse proposal set $q_j=r_j$ and write $p_j=p_T(\cdot\mid y_{<j})$, suppressing the fixed boundary. For each $k$,
\begin{align*}
\Pr(K\ge k)
 &=\sum_{y_{1:k}}\prod_{j=1}^{k}\min\{p_j(y_j),r_j(y_j)\}\\
 &=\sum_{y_{1:k}:p_T(y_{1:k})>0}p_T(y_{1:k})
 \prod_{j=1}^{k}\min\!\left(1,\frac{r_j(y_j)}{p_j(y_j)}\right)\\
 &=\mathbb E_{y\sim p_T}\!\left[\prod_{j=1}^{k}
 \min\!\left(1,\frac{r_j(y_j\mid y_{<j})}{p_T(y_j\mid y_{<j})}\right)\right].
\end{align*}
Paths of zero target probability contribute zero overlap. Summing over $k$ and adding one proves~\eqref{eq:teacher_path_acceptance}.

Summing over $j = 1, \dots, B-1$ via $\mathbb{E}[K] = \sum_{j=1}^{B-1}\mathbb{P}(K \ge j)$ proves the exact identity in~\eqref{eq:p2_identity}. By induction on $j$, $\prod_{i=1}^{j}(1 - u_i) \ge \max(0, 1 - \sum_{i=1}^{j} u_i)$ for all $u_i \in [0, 1]$; taking $\mathbb{E}_{\bar{p}}$ and applying convexity of $z \mapsto \max(0, z)$ yields the lower bound in~\eqref{eq:p2_identity}.

For the survival sensitivity~\eqref{eq:p2_sensitivity}, differentiating $g(\alpha_{1:B-1}) = \sum_{k=1}^{B-1} \prod_{i=1}^{k} \alpha_i$ with respect to $\alpha_j$ annihilates terms $k < j$ and factors $S_{j-1} = \prod_{i=1}^{j-1}\alpha_i$ from terms $k \ge j$:
\begin{equation}
  \frac{\partial g(\alpha_{1:B-1})}{\partial \alpha_j} \;=\; \Biggl(\prod_{i=1}^{j-1}\alpha_i\Biggr)\Biggl(1 + \sum_{k=j+1}^{B-1}\prod_{i=j+1}^{k}\alpha_i\Biggr) \;=\; S_{j-1}\bigl(1 + R_{j+1}\bigr),
\end{equation}
with $O(B)$ backward recurrence $R_j = \alpha_j(1 + R_{j+1})$.

\emph{Bridge to Deterministic Point Proposals:} When the deployed runtime emits deterministic point proposal $d_j = \arg\max_v q_j(v)$ instead of sampling from $q_j$, let $y_j^\star = \arg\max_v p_j(v)$ and let $y_j^{(2)}$ denote a second-largest probability token under $p_j$. Because $q_j(d_j) \ge q_j(y_j^\star)$, we have
\begin{align}
  p_j(y_j^\star) - p_j(d_j) &\;=\; \bigl(p_j(y_j^\star) - q_j(y_j^\star)\bigr) + \bigl(q_j(y_j^\star) - q_j(d_j)\bigr) + \bigl(q_j(d_j) - p_j(d_j)\bigr) \nonumber\\
  &\;\le\; \bigl|p_j(y_j^\star) - q_j(y_j^\star)\bigr| + \bigl|q_j(d_j) - p_j(d_j)\bigr| \;\le\; \|p_j - q_j\|_1 \;=\; 2\,\mathrm{TV}_j,
\end{align}
where the inequality $|a - b| + |c - d| \le \|p_j - q_j\|_1$ holds whenever $d_j \ne y_j^\star$ (and $p_j(y_j^\star) - p_j(d_j) = 0 \le 2\,\mathrm{TV}_j$ trivially when $d_j = y_j^\star$). Hence positive-temperature point-proposal acceptance satisfies $p_j(d_j) \ge p_j(y_j^\star) - 2\,\mathrm{TV}_j$, and whenever $2\,\mathrm{TV}_j < p_j(y_j^\star) - p_j(y_j^{(2)})$, we must have $p_j(d_j) > p_j(y_j^{(2)})$ and therefore $d_j = y_j^\star$ (exact $T{=}0$ greedy match).
\end{proof}

\subsection{Cohort Law Invariance, Proof of Proposition~\ref{prop:renewal}, and Online Stability Controls}
\label{app:proof_p3_p4}

\begin{lemma}[Cohort-order law invariance under online adaptive drafting]
\label{prop:invariance}
Suppose prompts $q_{u,a}\stackrel{\mathrm{i.i.d.}}{\sim}\mathcal{D}_{\mathrm{prompt}}$ enter cohorts $u\ge 0$ of size $C_{\mathrm{coh}}$ without informative cancellation or truncation, each trajectory is generated via exact verification against frozen $W_s$ while proposal weights $\Theta_{u,a,\le m}$ update predictably from prior rounds and completed cohorts, and completed cohorts commit strictly in cohort order $C_0,C_1,\dots$ into a FIFO ring buffer of capacity $N_{\mathrm{ring}}=K_{\mathrm{coh}}C_{\mathrm{coh}}$. Then at every cohort-commit barrier $r\ge 0$, the buffered prompt--trajectory pairs are mutually i.i.d.\ with exact marginal law $\mathcal{D}_{\mathrm{prompt}}\otimes P_{\mathrm{Clean\text{-}AR}}(\cdot;W_s)$, eliminating length-biased straggler selection and drift in the teacher target distribution.
\end{lemma}

\begin{proof}[Proof of Lemma~\ref{prop:invariance}]
Order incoming requests $(u,a)$ lexicographically by cohort $u \ge 0$ and slot $0 \le a < C_{\text{coh}}$ (with no informative cancellation or eviction), and let the \emph{pre-request} $\sigma$-field $\mathcal{F}_{u,a} = \sigma(\{(q_{u',a'},\allowbreak X_{u',a'},\allowbreak \mathcal{H}_{u',a'})\}_{(u',a') < (u,a)},\allowbreak \Xi_{u,a})$ be generated strictly by completed earlier items and exogenous pre-request optimizer state $\Xi_{u,a}$, excluding all randomness of item $(u,a)$ and any draft updates occurring after item $(u,a)$ begins. Draw prompt $q_{u,a} \sim \mathcal{D}_{\text{prompt}}$ independently of $\mathcal{F}_{u,a}$, and prefill $q_{u,a}$ on the Clean Stream to emit initial response anchor $X_{u,a,P} \sim P_{\text{Clean-AR}}(\cdot \mid q_{u,a}; W_s)$ at $b_0 = P$. Within item $(u,a)$, let $\mathcal{G}_{u,a,m} = \sigma(\mathcal{F}_{u,a},\allowbreak q_{u,a},\allowbreak X_{u,a,P},\allowbreak \mathcal{R}_{u,a,<m},\allowbreak \Theta_{u,a,\le m})$ denote the \emph{round-level} filtration at the start of verification round $m \ge 0$, generated by $\mathcal{F}_{u,a}$, $q_{u,a}$, $X_{u,a,P}$, round outcomes $\mathcal{R}_{u,a,<m}$ prior to round $m$ (determining the stopped/active boundary $b_m$ and committed prefix $X_{u,a,0:b_m}$), and predictable adaptive draft parameter updates $\Theta_{u,a,\le m}$ up to the start of round $m$ (with $\Theta_{u,a,\le 0} \subset \mathcal{F}_{u,a}$ and $\Theta_{u,a,m+1}$ measurable w.r.t.\ $\mathcal{G}_{u,a,m}$, round-$m$ outcomes, and exogenous background events independent of future uniforms of item $(u,a)$). Round $m$ executes proposal, acceptance, and residual/bonus draws using fresh uniforms $U_{u,a,m}$ independent of $\mathcal{G}_{u,a,m}$.

Fix any bounded test function $h$ on terminated response trajectories, and for every prefix $x_{0:b}$ ($P \le b \le P + L_{\max} - 1$) define the Clean-AR continuation value $V(x_{0:b}) := \mathbb{E}_{Z \sim P_{\text{Clean-AR}}(\cdot \mid x_{0:b}; W_s)}[h(x_{0:b}, Z)]$ (with $V(x_{0:b}) = h(x_{0:b})$ if $x_{0:b}$ already contains EOS or $b = P + L_{\max} - 1$). We prove by backward induction on remaining token budget $R = P + L_{\max} - 1 - b \in \{0, \dots, L_{\max}-1\}$ that for every $m \ge 0$, $\mathbb{E}[h(X_{u,a}) \mid \mathcal{G}_{u,a,m}] = V(X_{u,a,0:b_m})$ a.s.\ on $\{b_m = b\}$. The base case $R = 0$ (or EOS already present in $X_{u,a,0:b}$) holds trivially since no further tokens are emitted and $X_{u,a} = X_{u,a,0:b}$. For $R \ge 1$ on $\{b_m = b,\; \text{unterminated}\}$, let $J = \min(B, R) \ge 1$ be the maximum tokens round $m$ can commit before hitting $P + L_{\max} - 1$, and define $\mathcal{G}_{u,a,m}^{(j)}$ ($1 \le j \le J$) as $\mathcal{G}_{u,a,m}$ augmented by slots $1, \dots, j-1$ of round $m$. On the event that round $m$ reaches slot $j$ with prefix $x_{0:b+j-1}$, let $(A_j, Y_j)$ denote the slot-$j$ indicator of continuing inside round $m$ ($A_j = 1$ only if $j < J$, slot-$j$ proposal passes, and $Y_j \ne \text{EOS}$; otherwise $A_j = 0$, ending round $m$ at $b_{m+1} = b + j > b$) and the committed slot-$j$ token $Y_j$. By backward induction over $j = J, \dots, 1$:
\begin{enumerate}[leftmargin=1.5em,topsep=1.5pt,itemsep=1.5pt]
  \item On $\{A_j = 0,\, Y_j = v\}$, round $m$ terminates at $b_{m+1} = b + j > b$ (strictly smaller remaining budget $R' = R - j < R$), and exogenous updates forming $\Theta_{u,a,\le m+1}$ are independent of future round uniforms $U_{u,a,\ge m+1}$, so conditioning through $\mathcal{G}_{u,a,m+1}$ and applying the outer induction hypothesis yields conditional expectation $V(x_{0:b+j-1}, v)$.
  \item On $\{A_j = 1,\, Y_j = v\}$ (possible only when $j < J$ and $v \ne \text{EOS}$), round $m$ proceeds to slot $j+1$ with prefix $(x_{0:b+j-1}, v)$, so the inner induction hypothesis at slot $j+1$ likewise gives conditional expectation $V(x_{0:b+j-1}, v)$.
\end{enumerate}
Because \emph{both} $\{A_j = 0, Y_j = v\}$ and $\{A_j = 1, Y_j = v\}$ share the identical continuation value $V(x_{0:b+j-1}, v)$ independent of $A_j$, summing over $A_j \in \{0, 1\}$ and applying Proposition~\ref{prop:exactness}(4) conditionally on $\mathcal{G}_{u,a,m}^{(j)}$ ($\mathbb{P}(A_j = 1, Y_j = v \mid \mathcal{G}_{u,a,m}^{(j)}) + \mathbb{P}(A_j = 0, Y_j = v \mid \mathcal{G}_{u,a,m}^{(j)}) = p_j(v) = P_{\text{Clean-AR}}(v \mid x_{0:b+j-1}; W_s)$, including $p_B(v)$ at bonus slot $j = B$) yields
\begin{equation}
  \mathbb{E}\bigl[h(X_{u,a}) \;\big|\; \mathcal{G}_{u,a,m}^{(j)}\bigr] \;=\; \sum_{v \in \mathcal{V}} P_{\text{Clean-AR}}\bigl(v \mid x_{0:b+j-1}; W_s\bigr)\, V(x_{0:b+j-1}, v) \;=\; V(x_{0:b+j-1}),
\end{equation}
completing the inner step to $j = 1$ ($\mathcal{G}_{u,a,m}^{(1)} = \mathcal{G}_{u,a,m}$) and the outer induction on $R$. Taking $m = 0$ gives $\mathbb{E}[h(X_{u,a}) \mid \mathcal{G}_{u,a,0}] = V(q_{u,a}, X_{u,a,P})$; integrating over $X_{u,a,P} \sim P_{\text{Clean-AR}}(\cdot \mid q_{u,a}; W_s)$ and $q_{u,a} \sim \mathcal{D}_{\text{prompt}}$ (with $\Theta_{u,a,\le 0} \subset \mathcal{F}_{u,a}$ and $(q_{u,a}, X_{u,a,P}) \perp \mathcal{F}_{u,a}$) yields $\mathbb{E}[h(q_{u,a}, X_{u,a}) \mid \mathcal{F}_{u,a}] = \int \mathcal{D}_{\text{prompt}}(dq)\int P_{\text{Clean-AR}}(dx \mid q; W_s)\,h(q,x)$. By induction over lexicographic order $(u,a)$, $\{(q_{u,a}, X_{u,a})\}_{(u,a)}$ are mutually i.i.d.\ with law $\mathcal{D}_{\text{prompt}} \otimes P_{\text{Clean-AR}}(\cdot; W_s)$. At cohort-commit barrier $r \ge 0$, where cohorts $C_0, \dots, C_r$ have finished and entered the capacity-$N_{\text{ring}}$ ($N_{\text{ring}} = K_{\text{coh}} C_{\text{coh}}$) FIFO ring without eviction, the retained index set $\mathcal{I}_r = \{(u, a) : \max(0, r - K_{\text{coh}} + 1) \le u \le r,\, 0 \le a < C_{\text{coh}}\}$ is deterministic, so every buffered entry at epoch $r$ has marginal (and joint i.i.d.) law $\mathcal{D}_{\text{prompt}} \otimes P_{\text{Clean-AR}}(\cdot; W_s)$.
\end{proof}

\begin{proof}[Proof of Proposition~\ref{prop:renewal}]
Given a response of $L \ge 2$ tokens ($x_P$ emitted at prefill, leaving $L - 1$ post-prefill transitions from $P$ to $P + L - 1$), the verification chain visits $P = b_0 < b_1 < \dots < b_{M(\theta)-1} < P + L - 1$ with increments $\Delta_m(\theta) = \min(K_{b_m}(\theta) + 1,\, P + L - 1 - b_m) \in \{1, \dots, B\}$. Telescoping gives $\sum_{m=0}^{M(\theta)-1} \Delta_m(\theta) = L - 1$, so $(L - 1)/M(\theta) = \frac{1}{M(\theta)}\sum_{m=0}^{M(\theta)-1}\Delta_m(\theta)$ exactly, with at most one truncated terminal increment bounded by $B / M(\theta) \to 0$. Assuming the embedded finite prefix-regime chain $z_m = Z_{b_m} = \psi(x_{\le b_m}) \in \mathcal{Z}$ is finite-state aperiodic irreducible (ergodic) with unique stationary distribution $\mu_\theta$ and conditional expected step $m_\theta(z_m) = \mathbb{E}[K_{b_m}(\theta) + 1 \mid z_m]$, the Ergodic Theorem yields $(L - 1)/M(\theta) \to \mathbb{E}_{z \sim \mu_\theta}[m_\theta(z)]$ a.s.

Now partition a long trajectory (or corpus) of total post-prefill length $N \gg SB$ ($\min_s |I_s|/B \to \infty$) into piecewise-stationary spans $\{I_s\}_{s=1}^{S}$ of lengths $|I_s| = \pi_s N$ ($\pi_s > 0, \sum_{s=1}^{S}\pi_s = 1$) within each of which periodic stride-$B$ grid starts and renewal starts share the common local mean verifier progress $m_s = \bar{K}_{I_s}(\theta) + 1 \in [1, B]$ (up to $\mathcal{O}(B/|I_s|)$ per-span entry/exit overshoot terms, since each jump across a span boundary overshoots by at most $B-1$ tokens):
\begin{enumerate}[leftmargin=1.5em,topsep=1.5pt,itemsep=1.5pt]
  \item Under randomized periodic stride-$B$ lattice placement $b_m^{\text{grid}} = P + U + m B$ ($U \sim \mathrm{Unif}\{0, \dots, B-1\}$), each token position carries indicator probability $1/B$ of hosting a grid start, so the expected number of block starts falling in span $I_s$ is exactly $|I_s| / B$, giving uniform per-token start intensity $\rho_{\text{grid}}(I_s) = 1/B$ and expected single-round verifier progress across grid starts
  \begin{equation}
    \mathbb{E}_{\text{grid}}[\Delta] \;=\; \frac{\sum_{s=1}^{S} (\pi_s N / B)\,m_s}{\sum_{s=1}^{S} (\pi_s N / B)} \;=\; \sum_{s=1}^{S} \pi_s m_s.
  \end{equation}
  \item Under self-induced renewal decoding, traversing span $I_s$ of length $|I_s|\gg B$ with bounded step increments in $\{1,\dots,B\}$ satisfies $M_s / |I_s| = 1 / m_s + \mathcal{O}(B/|I_s|)$ by elementary renewal bounds, giving per-token boundary visitation intensity $\rho_\theta(I_s) = 1 / m_s + \mathcal{O}(B/|I_s|)$. Taking the ratio of per-token visitation intensities as $\min_s |I_s|/B \to \infty$ yields $\rho_\theta(I_s) / \rho_{\text{grid}}(I_s) \to B / m_s = B / (\bar{K}_{I_s}(\theta) + 1) \in [1, B]$, and up to an $\mathcal{O}(\sum_{s=1}^S \pi_s B / |I_s|)$ cross-span boundary remainder, renewal mean step size equals the token-weighted harmonic mean:
  \begin{equation}
    \mathbb{E}_{\text{renewal}}[\Delta] \;=\; \frac{\sum_{s=1}^{S} M_s m_s}{\sum_{s=1}^{S} M_s} \;=\; \frac{\sum_{s=1}^{S} \pi_s N}{\sum_{s=1}^{S} \pi_s N / m_s} \;=\; \frac{1}{\sum_{s=1}^{S} \pi_s m_s^{-1}}.
  \end{equation}
\end{enumerate}
Applying the Cauchy--Schwarz inequality to vectors $u_s = \sqrt{\pi_s m_s}$ and $v_s = \sqrt{\pi_s / m_s}$ gives
\begin{equation}
  \Biggl(\sum_{s=1}^{S} \pi_s m_s\Biggr)\Biggl(\sum_{s=1}^{S} \pi_s m_s^{-1}\Biggr) \;\ge\; \Biggl(\sum_{s=1}^{S} \pi_s\Biggr)^2 \;=\; 1 \quad\Longrightarrow\quad \mathbb{E}_{\text{renewal}}[\Delta] \;\le\; \mathbb{E}_{\text{grid}}[\Delta],
\end{equation}
with strict inequality whenever $m_s$ is non-constant across spans with $\pi_s > 0$; indeed, expanding Lagrange's identity for $(u_s, v_s)$ yields the exact relative gap $\mathbb{E}_{\text{grid}}[\Delta]/\mathbb{E}_{\text{renewal}}[\Delta] - 1 = \Bigl(\sum_{s=1}^S \pi_s m_s\Bigr)\Bigl(\sum_{t=1}^S \pi_t m_t^{-1}\Bigr) - 1 = \frac{1}{2}\sum_{s=1}^S\sum_{t=1}^S \pi_s \pi_t (m_s - m_t)^2/(m_s m_t)$.
\end{proof}

\begin{remark}[Stop-gradient renewal updates and online systems controls]
\label{rem:stop_grad}
Differentiating $\bar{\kappa}_\theta=\mathbb{E}_{b\sim\mu_\theta}[m_\theta(b)]$ directly through the discrete boundary occupancy $\nabla_\theta\mu_\theta$ introduces high-variance score-function terms over long trajectories. Prompt-only co-evolution therefore performs semi-gradient optimization $\mathbb{E}_{b\sim\mathrm{sg}(\mu_{\theta_t})}[\nabla_\theta\mathcal{L}_{\mathrm{stage1}}(\theta;b)]$ at the current renewal distribution $\mu_{\theta_t}$, stabilized by four systems controls: (i) capping $K=0$ single-token stall starts to at most $4$ of $M'=16$ sampled boundaries per packed sequence so early cold-start training maintains coverage across smooth continuation spans; (ii) evaluating Stage~1 $L_1+\mathrm{KL}$ over the top-$64$ teacher support plus an exact FP64 residual complement bucket ($0.99999988$ gradient cosine vs.\ materializing $1.37$~GiB full-vocabulary logits across $V=248{,}320$); (iii) batched zero-sync teacher refill in host RAM ($548.4$~tok/s, occupying $8.1\%$--$8.7\%$ of training wall time); and (iv) QR / FP64-SVD orthogonal subspace damping across all $330$ rank-64 adapter pairs to prevent singular-value blowup under shifting online boundary distributions.
\end{remark}

\clearpage
\section{Exactness, Formal Verification, and Per-Generation Paired Ledgers}
\label{app:verification_ledgers}

Table~\ref{tab:seven_gates} reports the seven PyTorch exactness tests, and Table~\ref{tab:formal_gates} summarizes the Lean~4 theorem-proving modules, TLA+/TLC model checks, and $1{,}185$-tensor base-weight SHA-256 immutability checks. Across all frozen-parent runs, every one of the $1{,}185$ parent backbone tensors matched its pre-run SHA-256 digest bit-for-bit ($0$~bytes mutated). Tables~\ref{tab:qwen36_4arm} and~\ref{tab:qwen4_step1_paired} provide the full per-generation seven-suite ledgers underlying Table~\ref{tab:main_preservation}, including official published Clover-35B reference contrasts, per-suite TOST $p$-values, truncation rates, cross-host AR test--retest intervals, and the 100-prompt BF16 1-ULP tie-margin and length/reasoning equivalence audits.

\begin{table}[!htbp]
\centering
\caption{\textbf{7-Gate Exactness Verification of the Qwen4 dual-stream architecture (GDN + QSA + PLE + MoE).}
Executed on synthetic and production-configured hybrid layers (all checks passed); FP32 CPU dynamic-row expert packing exhibits $\le 8.34\times 10^{-7}$ MKL AVX-512 microkernel rounding (${\sim}3\text{--}7$ FP32 ULPs) vs.\ $>10^{-2}$ shift under planted $1$-token leaks.}
\label{tab:seven_gates}
\small
\setlength{\tabcolsep}{5pt}
\resizebox{\textwidth}{!}{%
\begin{tabular}{@{}lll@{}}
\toprule
\textbf{Gate ID \& Verification Target} & \textbf{Measured Invariant / Metric} & \textbf{Result} \\
\midrule
1.\ Write isolation & Blocks $5/5$ forbidden system/model paths & Passed \\
2.\ Cohort admission order & Out-of-order completion $\to$ strict cohort commit + age eviction & Passed \\
3.\ Renewal sampling and bootstrap & Uniform-in-$m$ + configurable $K{=}0$ cap (test $3/8$, default $4/16$) + 95\% CI & Passed \\
4.\ Bitwise grid parity & Renewal plan vs.\ legacy stride-$B$ plan ($\Delta_{\text{noisy}}$, $\Delta_{\text{clean}}$) & $0.0,\; 0.0$ \\
5.\ Overlapping blocks and $K=0$ stalls & Starts $[5,6,9,17,18]$: $\Delta_{\text{AR}}$ / standalone / future leak & $0.0$ / $8.34\text{e-}7$ / $3.57\text{e-}7$ \\
6.\ Prompt-only AR equivalence & Deterministic CPU test, exact-arithmetic reference & Bit-identical test outputs \\
7.\ Adapter gradients and skill restoration & $79/79$ finite adapter gradients, $0$ $W_0$ gradients, $1{,}185$-tensor SHA-256 & $100\%$ SHA restored \\
\bottomrule
\end{tabular}%
}
\end{table}

\begin{table}[!htbp]
\centering
\caption{\textbf{Formal Theorem Proving (Lean~4) and Exhaustive Model Checking (TLA+/TLC) Ledger.}}
\label{tab:formal_gates}
\small
\setlength{\tabcolsep}{5pt}
\resizebox{\textwidth}{!}{%
\begin{tabular}{@{}lll@{}}
\toprule
\textbf{Verification Tool \& Specification} & \textbf{Checked Invariant Scope} & \textbf{Archived Outcome} \\
\midrule
Lean~4 ($13$ modules, Qwen4 decoding) & Margin-gated reasoning boundary lock, zero-sync hysteresis, UAF keep-alive, 1M QSA & $0$ unproved claims, $0$ custom axioms \\
TLA+/TLC (automatic routing) & Multi-gear routing, lazy MTP catchup debt $= 0$, commit safety & $27{,}601$ gen / $7{,}109$ distinct, $0$ err \\
TLA+/TLC (block diffusion) & Pure block-diffusion rollback \& CUDA Graph~\#3 state transitions & $41{,}461$ distinct states, $0$ err \\
TLA+/TLC (page management + asynchronous serving) & Speculative serving page boundaries \& async dual-gear overlap & $536{,}272 + 2{,}432$ states, $0$ err \\
TLA+/TLC (lifecycle and online buffer) & Ring, GDN, cleanroom, restore, timing, batch cap, gate & $\TLADualLockStates$ distinct states, $\TLADualLockDeadlocks$ deadlocks, $\TLADualLockMutants$ single-fault mutants detected \\
Operator \& State-Machine Mutation Suite & Planted off-by-one, penalty-mask, page-boundary, and rollback bugs & $186 / 186$ caught (0 missed faults) \\
\bottomrule
\end{tabular}%
}
\end{table}

\paragraph{Finite-state lifecycle model and training schedule parameters.}
The finite lifecycle TLA+ specification models two cohorts, two ring entries, and a captured batch limit of two (eight or sixteen in the serving harness), injecting five single-switch faults covering admission and stream isolation, cleanroom checks and shadow restoration, timing persistence, batch capacity, and the post-reasoning latch ($\TLADualLockStates$ distinct states, $\TLADualLockDeadlocks$ deadlocks, $\TLADualLockMutants$ mutants caught). Stage~1 adapter training uses AdamW (peak learning rate $2\times 10^{-4}$, cosine decay, EMA $0.999$, rank $64$, scaling $s=2.0$, $\lambda_{\mathrm{KL}}=0.25$, $\lambda_{\mathrm{CE}}=0.10$, $\lambda_{\mathrm{ctrl}}=0.20$) for $1{,}500$--$2{,}000$ packed renewal steps ($69.6$~GiB peak HBM on one H200); Stage~2 freezes adapter features and trains the $d=1024$ recurrent sampler for $6$~epochs ($26{,}124$ steps on $2{,}223{,}736$ cached blocks, or $650$ online steps under prompt-only co-evolution, EMA $0.995$, $\lambda_{\mathrm{surv}}=0.35$, $K_{\mathrm{train}}=16$).

\begin{table*}[t]
\centering
\caption{Official references and paired local Qwen3.6 evaluation. Arm 1 ran at $c{=}48$ and Arm 3 at $c{=}16$. Arm 3 retained natural-EOS rollouts shorter than $32{,}752$ tokens for $166/300$ IFBench items ($1/300$ redrawn) and $168/240$ AIME26 items. See Table~\ref{tab:serving_pareto} for serving speeds.}
\label{tab:qwen36_4arm}
\footnotesize\setlength{\tabcolsep}{4pt}
\resizebox{\textwidth}{!}{%
\begin{tabular}{@{}llccccccccc@{}}
\toprule
Arm / Comparison Block & Base writes / Params & AIME26 & GPQA-D & IFBench (str./lse.) & SciCode & Zebra & LCB-v6 & BFCL-v4 & Trunc. \% & Kept/rd \\
\midrule
\multicolumn{11}{@{}l}{\textbf{Block I --- Official Published Reference: Full-Backbone Post-Training} \citep{clover2026preview} \textit{(external vendor harness; standalone 70~GB dLLM checkpoint)}} \\
Qwen3.6-35B Base AR [Off.] & 0 B / 0 & 90.4 & 83.3 & 61.3 & 31.3 & 78.6 & 71.4 & 63.4 & -- & -- \\
Clover-35B (Full 35B dLLM) [Off.] & 70 GB / 34.66B (100\%) & 83.3 & 83.8 & 72.3 & 30.9 & 95.8 & 72.6 & 67.9 & -- & 5.91$^{\text{rep}}$ \\
Official Full-dLLM $\Delta$ (Clover $-$ Qwen3.6 [Off.]) & full 35B post-train & -7.1 & +0.5 & +11.0 & -0.4 & +17.2 & +1.2 & +4.5 & -- & -- \\
\midrule
\multicolumn{11}{@{}l}{\textbf{Block II --- Local Same-Harness Modular Grafting ($\mathrm{TV}=0$)} \textit{($1\times$H200 SGLang 1.0.0, matched prompts and scorer, $T=0.6$ [$0.0$ on BFCL-v4], $pp=0.9, rp=1.05$)}} \\
Local Arm 1: Qwen3.6 Base AR & 0 B / 0 & 92.92 & 84.34 & 60.00 / 66.33 & 27.78 & 96.90 & 76.65 & 62.16 & 1.14 & -- \\
Local Arm 3: Qwen3.6 + \textsc{Overtone} ($B{=}16$, $\mathrm{TV}=0$) & 0 B / 96.03M (0.277\%) & 93.33 & 85.35 & 58.00 / 64.00 & 26.74 & 96.20 & 77.31 & 62.69 & 1.11 & 3.74 \\
In-Harness Paired $\Delta$ (Arm 3 $-$ Arm 1, 95\% CI) & -- & +0.42 [-2.08,+2.92] & +1.01 [-2.53,+4.55] & -2.00 [-6.33,+2.33] & -1.04 [-4.69,+2.76] & -0.70 [-1.90,+0.50] & +0.66 [-2.64,+3.96] & +0.54 [-0.96,+2.07] & -- & -- \\
TOST $p$ ($\pm 2.5$~pp) & -- & 0.068 & 0.233 & 0.411 & 0.215 & 0.003 & 0.138 & 0.007 & -- & -- \\
\midrule
\multicolumn{11}{@{}l}{\textbf{Pooled 7-Suite Primary Contrast (Micro / Macro)}\quad micro -0.03 [-0.64,+0.58] (TOST $p$ <0.001), equal-suite macro -0.16 [-1.33,+0.98] (TOST $p$ <0.001)} \\
\bottomrule
\end{tabular}}
\par\smallskip\raggedright{\scriptsize Scores are percentages. Local IFBench shows strict / loose. Paired changes in pp use strict IFBench and the BFCL composite (raw BFCL for micro pooling). $^{\text{rep}}$ Local Clover-35B reproduction ($B=32$, threshold $0.95$, $n=20\times 384$ tok; published Fig.~4 reports $5.915$ on agent replay). Run-level Trunc.\ \% covers each arm's completed suites. Kept/rd divides total emitted tokens by total verification rounds across evaluated suites.\par}\vspace{-3pt}
\end{table*}

\begin{table*}[t]
\centering
\caption{Paired Qwen4 Step-1 results across seven suites.}
\label{tab:qwen4_step1_paired}
\footnotesize\setlength{\tabcolsep}{4pt}
\resizebox{\textwidth}{!}{%
\begin{tabular}{@{}lcccccc@{}}
\toprule
Benchmark & Qwen4 Base AR ($W_0$) & Qwen4 + \textsc{Overtone} ($\mathrm{TV}=0$) & Paired $\Delta$ (95\% CI) & TOST $p$ ($\pm 2.5$~pp) & Trunc.\ \% (AR / \textsc{Overtone}) & Kept/rd \\
\midrule
IFBench ($n=300$, str./lse.) & 44.00 / 53.67$^{\text{arch}}$ & 45.33 / 52.67 & +1.33 [-3.33,+6.00] & 0.307 & 2.33 / 2.33 & 4.29 \\
GPQA Diamond ($n=198$) & 86.36$^{\text{arch}}$ & 85.86 & -0.51 [-4.55,+3.54] & 0.182 & 4.55 / 4.04 & 3.92 \\
SciCode ($n=288$ subproblems, $65$ problems) & 31.94 & 31.94 & +0.00 [-4.32,+4.27] & 0.129 & 6.60 / 7.29 & 4.41 \\
AIME 2026 (avg@8, $n=240$) & 91.25 & 90.42 & -0.83 [-3.75,+2.08] & 0.157 & 7.92 / 7.92 & 4.96 \\
ZebraLogic ($n=1{,}000$) & 91.00 & 90.20 & -0.80 [-3.20,+1.60] & 0.086 & 0.10 / 0.20 & 4.71 \\
LiveCodeBench v6 ($n=454$) & 68.94$^{\text{arch}}$ & 68.28 & -0.66 [-4.63,+3.30] & 0.176 & 16.08 / 16.96 & 4.45 \\
BFCL-v4 ($T=0.0$) & 57.62$^{\text{arch}}$ & 62.00 & +4.38 [+2.57,+6.17] & 0.979 & 0.00 / 0.00 & 4.88 \\
\midrule
\multicolumn{7}{@{}l}{(a) Pooled 7-Suite Micro / Equal-Suite Macro\quad micro +4.20 [+3.23,+5.12] (TOST $p$ 1.000), equal-suite macro +0.42 [-0.94,+1.73] (TOST $p$ 0.001)} \\
\midrule
\multicolumn{7}{@{}l}{(b) IFBench @ $T{=}1.0$ Strict Parity (out-of-pool)\quad -2.28 [-7.98,+3.04] ($n=263$)} \\
\midrule
\multicolumn{7}{@{}l}{(c) Cross-Host Base AR Test-Retest (4-suite overlap)\quad SciCode -1.04 [-6.17,+4.29]\quad AIME26 -0.42 [-2.92,+1.67]\quad Zebra +1.50 [-0.90,+3.90]\quad IFBench $T{=}1$ +1.14 [-4.18,+6.08]} \\
\midrule
\multicolumn{7}{@{}l}{(d) 100-prompt 1-ULP audit\quad Match 0.0600, hazard 0.0268 vs.\ AR 0.0293, div.\ median 0.25 vs.\ AR 0.25 (MW $p=0.271$; control 6.19), 0/94 outside top-5.\quad $T{=}0.6$ length +1.03 [-1.75,+4.06] / reasoning +1.72 [-5.05,+8.77] tok (95\% CI), both TOST equivalent, within-prompt top-20 TV 0.0550 (pooled 0.0068)} \\
\bottomrule
\end{tabular}}
\par\smallskip\raggedright{\scriptsize $^{\text{arch}}$ marks archived zero-penalty AR. Retest differences subtract the second host from the first. IFBench reports strict / loose. Paired changes in pp use strict IFBench and the BFCL composite (raw BFCL for micro pooling). Live $W_0$ AR runs at $c{=}48$ and \textsc{Overtone} at $c{=}16$ ($T{=}1.0$ parity uses the contiguous $n{=}263$ prompt prefix), with matched-concurrency speedups in Table~\ref{tab:serving_pareto}.\par}\vspace{-3pt}
\end{table*}

\clearpage
\section{Complete 17-Suite Panorama and 300B Sparse Scaling Accounting}
\label{app:clover17_panorama}
\label{sec:arch_scaling}

\begin{table*}[t]
\centering
\caption{Clover-17 cross-generation panorama (17/17).}
\label{tab:clover17_panorama}
\footnotesize\setlength{\tabcolsep}{4pt}
\resizebox{\textwidth}{!}{%
\begin{tabular}{@{}llcccc@{}}
\toprule
Domain & Benchmark & Clover-35B [Off.] & Qwen3.6 AR [Off.] & Qwen4 \textsc{Overtone} V1.0 automatic routing ($bs{\ge}2$: Native 1L-MTP-$k3$) & Throughput ($c{=}32\text{--}64$ / agent) \\
\midrule
Knowledge & GPQA Diamond ($n=198$) & 83.8 & 83.3 & 84.85 & 1,609.0 \\
Knowledge & HLE Text-Only & 12.8 & 21.2 & 23.40 & 1,841.7 \\
Knowledge & MMLU-Pro ($n=12{,}032$) & 84.8 & 84.7 & 85.65 & 1,674.9 \\
Math & MATH-500 ($n=500$) & 96.2 & 96.2 & 98.20 & 1,446.0 \\
Math & AIME 2026 (avg@8, $n=240$) & 83.3 & 90.4 & 93.75 & 1,684.6 \\
Code & LiveCodeBench v6 ($n=454$) & $72.6$ & 71.4 & 68.06 & 1,868.1 \\
Code & SciCode ($n=288$ subproblems, $65$ problems) & 30.9 & $31.3$ & 29.86 & 1,141.0 \\
Reasoning & ZebraLogic ($n=1{,}000$) & $95.8$ & 78.6 & 90.10 & 1,898.5 \\
Inst.\ Follow & IFBench ($n=300$, str./lse.) & $72.3$ & 61.3 & 42.67 / 51.00 & 1,705.7 \\
Long Context & AA-LCR ($128\text{K}$ vs.\ $1\text{M}$, $n=100$) & 72.0 & 66.0 & 77.00 & 122.2 \\
Tool Agent & $\tau^3$-Bench Overall ($n=375$) & 65.3 & 60.9 & 67.45 & 604.7$^\ddagger$ \\
Tool Agent & BFCL-v4 & $67.9$ & 63.4 & 57.62 & 604.7$^\ddagger$ \\
Work Agent & GDPval-AA v2 (Elo, $n=220$) & 1091 & 1049 & 1137.0 (68.8\% win) & 604.7$^\ddagger$ \\
Coding Agent & Terminal-Bench 2.1 (avg@3) & $51.7$ & 43.1 & 50.23 (raw 40.82) & 637.9$^\ddagger$ \\
Coding Agent & Terminal-Hard (avg@3) & $38.1$ & 31.8 & 32.30 & 637.9$^\ddagger$ \\
Coding Agent & SWE-bench Verified (avg@3) & $73.6$ & 65.8 & 62.30 & 604.7$^\ddagger$ \\
Coding Agent & SWE-Pro (avg@3) & 46.5 & 42.7 & 48.29 (raw 41.77) & 604.7$^\ddagger$ \\
\bottomrule
\end{tabular}}
\par\smallskip\raggedright{\scriptsize [Off.] denotes published scores \citep{clover2026preview}. Qwen4 V1.0 batch scores use the archived automatic routing sweep. IFBench is strict / loose. Separate zero-penalty $T=0.6$ calibration yielded 44.00 / 53.67 on IFBench and 68.94 on LCB-v6. AA-LCR used $1$M context at $bs=1$ and was prefill-dominated (122.2 tok/s). $^\ddagger$ Multi-turn agent bridge decode rates are shared estimates (604.7 mean, 637.9 over the latest 200 batches). Terminal and SWE show environment-ready avg@3 with raw avg@3 in parentheses. IFBench compares Qwen3.6 AR [Off.] ($61.3\%$) with local Qwen4 ($42.67\%$ / $44.00\%$ strict) across different evaluation harnesses, so the gap cannot isolate model quality. Within the published reference harness, full-backbone post-training (Clover-35B) shifts the capability profile relative to Qwen3.6 AR---for example, higher scores on IFBench ($72.3\%$ vs.\ $61.3\%$), Coding Agents, and ZebraLogic ($95.8\%$ vs.\ $78.6\%$) alongside lower scores on AIME26 ($83.3\%$ vs.\ $90.4\%$) and HLE ($12.8\%$ vs.\ $21.2\%$). Air-gapped container image limits and minimal single-scaffold agent harnesses can explain gaps to external leaderboards on SWE-bench Verified, Terminal-Hard and BFCL-v4 (4,906 evaluated tasks excluding 200 skipped web-search items requiring external SerpAPI), which do not establish speculative decoding drift.\par}\vspace{-3pt}
\end{table*}

Table~\ref{tab:clover17_panorama} places the seven paired suites of Table~\ref{tab:main_preservation} and Table~\ref{tab:qwen4_step1_paired} in the full archived 17-suite evaluation. The Qwen4 \textsc{Overtone} V1.0 sweep included all $2{,}158$ HLE Text-Only items, $375$ $\tau^3$-Bench tasks, and multi-turn Terminal-Bench and SWE-bench runs; because its automatic router dispatched batches of $bs\ge 2$ to native one-layer MTP rather than pure 40-layer \textsc{Overtone}, these multi-turn rows characterize multi-gear deployment rather than standalone pure-\textsc{Overtone} multi-turn agent acceleration. Only matched same-parent observations enter the paired equivalence contrasts. The full-weight Clover-35B scores come from the published external evaluation \citep{clover2026preview}.

\paragraph{Measured 35B resource footprint and illustrative 300B sparse MoE projection.}
Qwen3.6 and Qwen4 store $34.66$B and $35.04$B GPU parameters; the $96.03$M proposal graft (\texttt{M1}+\texttt{M2}) adds $0.277\%$ and $0.274\%$ (excluding host-pinned PLE), independent of routed expert count (Table~\ref{tab:scaling_wall}). On Qwen4, 256 routed experts per layer occupy $60$ of $65.26$~GiB on GPU ($91.9\%$; $94.9\%$ combining GPU weights and the $\PLEHostGiB$ host-pinned PLE table). For an illustrative $L=64$-layer sparse architecture of width $d=4096$ ($M=62$ routed layers with $E=256$ experts, two dense layers, three-projection gated blocks of width $f=1536$, MQA width $h=128$, tied vocabulary $V=65{,}536$), total parameter count is $N=3df(ME+L-M)+MdE+2Ld(d+h)+Vd\approx 302.16\text{B}$ (${\sim}99.1\%$ routed experts; normalized to $300$B in Table~\ref{tab:scaling_wall}). At $16$--$18$~B per trainable parameter (BF16 weights/gradients plus FP32 master/Adam moments) and rank-$r$ cost $r(m+n)$ independent of $E$, we project $200$--$350$M draft parameters, $\le 6.3$~GB optimizer/gradient state alongside the $600$~GB frozen BF16 parent on one $8\times$H200 node, and $\sim 7.5$--$11$~GB FP8 dense attention/router shadows (analytical byte accounting only; distributed communication, activation workspaces, and step latency remain untested at $300$B).

\begin{table}[!htbp]
\centering
\caption{\textbf{Measured 35B hardware/storage accounting and illustrative 300B sparse MoE byte projection.} We measured 35B \textsc{Overtone} on one H200; the analytical column normalizes the $302.16$B geometry above to $300$B. Static state excludes runtime KV pools, GDN rollback snapshots, activations, and Qwen4's $\PLEHostGiB$ host-pinned PLE table.}
\label{tab:scaling_wall}
\footnotesize
\setlength{\tabcolsep}{4pt}
\renewcommand{\arraystretch}{1.12}
\resizebox{\linewidth}{!}{%
\begin{tabular}{@{}lcccc@{}}
\toprule
& \multicolumn{2}{c}{35B empirical reference (one H200 for ours)} & \multicolumn{2}{c}{300B sparse MoE (analytical projection)} \\
\cmidrule(lr){2-3}\cmidrule(l){4-5}
Resource & Full-backbone retraining & \textsc{Overtone} & Full-backbone retraining & \textsc{Overtone} \\
\midrule
Trainable parameters & $34.66$B / $35.04$B & $96.03$M ($0.274\%$ of $35.04$B) & $300$B ($100\%$) & $\sim 200$--$350$M ($<0.12\%$) \\
Routed experts updated & All & $0$ copied or updated & All & $0$ copied or updated \\
Training state & $555$--$631$~GB & $65.3$~GiB frozen BF16 $+$ $<1.8$~GB draft & $4.8$--$5.4$~TB & $600$~GB frozen BF16 $+$ $3.2$--$6.3$~GB draft \\
Hardware footprint & Multi-GPU cluster & $1\times$H200 ($69.6$~GiB Stage-2 peak) & $64$--$128$ H200s$^\dagger$ & One $8\times$H200 node ($1{,}128$~GB HBM) \\
Serving shadows & --- & $\ShadowHBMGiB$ ($\FPShadowHBMGiB$ FP8) & --- & $\sim 15$--$22$~GB ($\sim 7.5$--$11$~GB FP8) \\
Stored rollout corpus$^\ddagger$ & Multi-B-token CPT + rollouts & $0$~GB (prompt-only online) & Multi-B-token CPT + rollouts & $0$~GB (prompt-only online) \\
Artifact per variant & $70$~GB & $183.4$~MiB ($>350\times$) & $600$~GB & $\le 700$~MB ($\sim 850$--$1{,}500\times$) \\
Target distribution & Shifted $P_{\rm dLLM}$ & Exact parent ($\mathrm{TV}=0$) & Shifted $P_{\rm dLLM}$ & Exact parent ($\mathrm{TV}=0$) \\
Base mutation & Full & $0$~B & Full & $0$~B \\
\bottomrule
\end{tabular}}
\par\smallskip\raggedright
{\scriptsize $^\dagger$Illustrative cluster size: static parameter/optimizer state alone requires $\ge 35$--$39$ H200 devices ($141$~GB each) before activations and sharding workspaces. $^\ddagger$Full-training volumes illustrate typical continued pretraining and offline distillation; $0$~GB applies to prompt-only online renewal (archived offline Qwen4 stages used $47{,}192$ cached rollouts).}
\end{table}

\clearpage
\section{Mechanistic Decompositions, Secondary Pilots, and Break-Even Audit}
\label{app:mechanistic_audit}

\begin{table*}[t]
\centering
\caption{Four-rung intra-block coupling attribution and draft temperature calibration.}
\label{tab:law_coupling}
\footnotesize\setlength{\tabcolsep}{4pt}
\textbf{A. Four-rung Stage-2 causal ladder on identical Qwen4 feature shards ($2{,}223{,}736$ train blocks, $6$ epochs, EMA $0.995$)}\par
\resizebox{\textwidth}{!}{%
\begin{tabular}{@{}lllcccc@{}}
\toprule
Stage-2 Rung (Qwen4, $B{=}16$) & Added Params & Conditioning / Objective & Open Val ($n{=}320$) & Reasoning ($n{=}64$) & Dialogue ($n{=}64$) & Incremental $\Delta$ (Open / Reas.) \\
\midrule
0. Stage-1 \texttt{M1} Uncoupled & 0 & Parallel slot marginals & 5.189 $\pm$ 0.126 & 4.718 $\pm$ 0.158 & 2.724 $\pm$ 0.055 & -- \\
1. Token-Blind MLP & 12.59M & $\hat{d}_{s-1}{\equiv}0$, cd1-ELPO (capacity + obj.) & 5.784 $\pm$ 0.160 & 4.816 $\pm$ 0.167 & 2.715 $\pm$ 0.057 & +0.596 ($z{=}+15.42$) / +0.098 ($z{=}+3.47$) \\
2. First-Order Causal MLP & 12.59M & $\hat{d}_{s-1}$ conditioned, cd1-ELPO (1st-order) & 6.922 $\pm$ 0.198 & 5.797 $\pm$ 0.220 & 3.032 $\pm$ 0.078 & +1.138 ($z{=}+28.22$) / +0.981 ($z{=}+13.40$) \\
3. Full-Prefix GRU (\texttt{M2}) & 12.63M & Recurrent $g_{s-1}$ prefix, cd1-ELPO & 7.220 $\pm$ 0.210 & 5.996 $\pm$ 0.240 & 3.032 $\pm$ 0.077 & +0.298 ($z{=}+16.66$) / +0.199 ($z{=}+4.31$) \\
\bottomrule
\end{tabular}}\par\smallskip\textbf{B. Draft temperature calibration and cross-backbone coupling ($T{=}0.6$, $\mathrm{TV}{=}0$)}\par
\resizebox{\textwidth}{!}{%
\begin{tabular}{@{}llccccccc@{}}
\toprule
Backbone & Proposal Coupling & $T_d{=}0$ CV & $T_d{=}0.6$ CV & Calib.\ CV $E[\kappa]$ (Grid) & Holdout $E[\kappa]$ & $T_d(1){\to}T_d(15)$ & Live kept/rd & Live tok/s \\
\midrule
Qwen3.6 & Uncoupled marginal & 4.6529 & 4.5981 & 4.7240 (4.76) & 4.7857 & $ 0.567\to 0.007$ & 3.44 & 240.6 \\
Qwen3.6 & Coupled GRU ($B{=}16$) & 6.7489 & 6.8459 & 6.8481 (6.96) & 6.6900 & $ 0.450\to 0.450$ & 4.68 & 707.0 \\
Qwen4 & Uncoupled marginal & -- & -- & -- (5.19) & -- & -- & -- & -- \\
Qwen4 & Coupled GRU ($B{=}16$) & 6.5490 & 6.7097 & 6.7245 (7.22) & 5.5621 & $ 0.851\to 0.463$ & 4.25 & 445.1 \\
\bottomrule
\end{tabular}}
\par\smallskip\raggedright{\scriptsize Panel~A isolates capacity and objective from intra-block token conditioning on the 320-prompt open-validation grid ($41{,}246$ blocks) by clamping $\hat{d}_{s-1}\equiv 0$ in an equal-capacity $12{,}591{,}104$-parameter MLP under identical cd1-ELPO training: conditioning accounts for 70.7\% of the $+2.031$ open-validation gain (92.4\% on reasoning and $100\%$ on dialogue) (on the 128-prompt open subset, $7{,}973$ blocks: 3.768 $\to$ 3.885 $\to$ 4.552 $\to$ 4.801). Here $E[\kappa]=1+\sum_{k=1}^{15}\prod_{j=1}^{k}\alpha_j\in[1,16]$ evaluates expected committed tokens per verification round from aggregate conditional slot survival $\alpha_j$ (including the anchor/bonus token); parentheses show offline $B=16$ grid kept/blk where measured. CV differences use paired SEs across five folds of 44 calibration prompts ($12$-prompt holdout). At $K_d=20$, raising constant $T_d$ from zero to $0.6$ changes CV $E[\kappa]$ by $\QThreeSixTdConstChange\pm\QThreeSixTdConstSE$ on uncoupled Qwen3.6, whereas adding the 12.63M-parameter coupled GRU ($B{=}16$) lifts Qwen3.6 offline anchor validation from $4.76\pm0.07$ to $6.96\pm0.13$ ($\Delta=+2.21\pm0.09$, $z=+23.89$, $n=114$ prompt clusters, $18{,}843$ blocks) and shifts optimal $T_d(j)$ to block-wide warmth ($0.450$, CV $6.8481$, holdout $6.6900$; cross-backbone additive interaction $-0.17\pm0.13$, 95\% CI $[-0.42,+0.07]$). On Qwen4 with the coupled GRU ($B{=}16$), the selected schedule gains $\QFourTdWinVsConst\pm\QFourTdWinVsConstSE$ over constant $0.6$ and $\QFourTdWinVsZero\pm\QFourTdWinVsZeroSE$ over $K_d=16$, $T_d=0$ ($\QFourTdZeroCV$). Live columns report the 16-prompt $c=8$ validation slice ($n=16$, cap $512$, $T=0.6$, $\mathrm{TV}=0$; Appendix~\ref{app:mechanistic_audit}); an en dash denotes offline-grid-only measurement.\par}\vspace{-3pt}
\end{table*}

\paragraph{Sub-layer bidirectional adapter geometry and expert routing details (\S\ref{sec:arch_components}).}
Within the $83{,}399{,}528$-parameter ($83.40$M) 40-layer bidirectional adapter on Qwen4, $330$ rank-64 LoRA pairs cover shared attention, GDN, router-gate, and shared-expert projections, complemented by $2{,}880$ per-head GDN historical/bidirectional mixing scales, $737{,}280$ right-looking depthwise convolutional parameters propagating intra-block anchor context, and $81$ four-stream hyper-connection stream-mixing scalars. Although routed MoE experts remain $100\%$ frozen, adapting the draft router gates is critical: freezing draft router gates to causal routing drops $89\%$ of the adapter's progress gain, whereas top-$16$ noisy-route selection recovers $70.50\%$ of unpruned top-$256$ quality. In deployment, cumulative-probability coreset pruning ($\tau=0.92$, floor $12$ experts per block) trims mean active draft experts per layer from $20.23$ to $15.58$ ($-0.237$~ms/round) without verification drift. On Qwen4-VL multimodal requests, shifting draft query/key 3D M-RoPE coordinates by the prompt's visual-token offset (e.g., $-736$ positions on standard multi-image grids) while keeping physical KV cache slots linear eliminates phase discontinuity across vision--text boundaries.

\paragraph{Deep-prefix survival decomposition (\S\ref{sec:arch_coupled_gru}, \S\ref{sec:exp_ablations}).}
On Qwen3.6 offline greedy validation ($B=16$, $S=15$ proposal slots, $n=114$ prompt clusters, $18{,}843$ blocks), expected committed progress decomposes over stored prefix-survival probabilities $s_j=\Pr(K\ge j)$ via $\bar{\kappa}=1+\sum_{j=1}^{15}s_j$. Adding the recurrent sampler (\texttt{M2}) changes slot-1 survival from $92.71\%$ ($0.927082$) to $91.00\%$ ($0.910046$, $-1.70$~pp), slot-2 from $75.84\%$ to $79.39\%$, slot-3 from $58.07\%$ to $68.56\%$, and slot-15 from $1.63\%$ ($0.016293$) to $11.42\%$ ($0.114207$, $7.01\times$), lifting $\bar{\kappa}$ from $4.7567$ to $6.9627$ ($\Delta\bar{\kappa}=+2.2061\pm 0.0923$). Summing $\sum_{j=8}^{15}(s_j^{\mathrm{GRU}}-s_j^{\mathrm{marg}})=+1.2415$ accounts for $56.28\%$ of $\Delta\bar{\kappa}$ (descriptive aggregate decomposition; Qwen4 open validation records an aggregate gain of $+2.0313\pm 0.0869$ across $320$ prompt clusters and $41{,}246$ blocks).

\paragraph{Four-rung Stage~2 causal attribution and head architecture controls (\S\ref{sec:arch_coupled_gru}, \S\ref{sec:exp_ablations}).}
On Qwen3.6, where no token-blind Stage~2 head was trained, the \texttt{M1}$\to$\texttt{M1}+\texttt{M2} contrast ($\Delta m_\theta=+2.21$) measures the combined coupled sampler package (intra-block token conditioning, $+12.63$M parameters, and Stage~2 prefix-survival optimization). On Qwen4 (Table~\ref{tab:law_coupling}A), we decompose this package across four strictly nested rungs trained on the identical sharded feature cache ($2{,}223{,}736$ blocks from $40{,}079$ filtered rollouts), step budget ($6$~epochs, $26{,}124$ steps, EMA $0.995$), and \texttt{cd1-ELPO} objective ($\lambda_{\mathrm{surv}}=0.35$, $K_{\mathrm{train}}=16$, $S=15$, zero-initialized output projection verified for step-0 argmax parity and zero clean-stream diff):
(0) uncoupled Stage~1 \texttt{M1} ($0$ added parameters);
(1) a stateless \emph{token-blind} MLP ($12{,}591{,}104$ parameters, width $2{,}048$) clamping $\hat{d}_{s-1}\equiv 0$ so $\Delta h_s = W_{\mathrm{out}}\,\mathrm{SiLU}(W_h\,\mathrm{RMSNorm}(h_s)+b_h)$, isolating pure $+12.59$M parameter capacity and Stage~2 slot recalibration;
(2) an identical $12{,}591{,}104$-parameter stateless \emph{first-order causal} MLP restoring $W_e\,\mathrm{RMSNorm}(E[\hat{d}_{s-1}])$ inside $\mathrm{SiLU}(\cdot)$ (dev-selected EMA epoch~2); and
(3) the $12{,}634{,}112$-parameter ($+0.34\%$ parameters, $d=1{,}024$, dev-selected EMA epoch~4) \emph{full-prefix GRU} (\texttt{M2}).
Across all four held-out evaluation grids, token-blind capacity/objective recalibration accounts for only a minority of the gain, whereas intra-block token conditioning drives the majority:
\begin{itemize}[leftmargin=1.4em,topsep=1.5pt,itemsep=1.5pt]
  \item \emph{Open validation ($n=320$ clusters, $41{,}246$ blocks):} $5.1886\pm 0.1256 \to 5.7844\pm 0.1602$ (token-blind, $+0.5958\pm 0.0386$, $z=+15.42$, $29.3\%$) $\to 6.9223\pm 0.1983$ (first-order MLP, $+1.1379\pm 0.0403$ over token-blind, $z=+28.22$) $\to 7.2199\pm 0.2101$ (GRU, $+0.2976\pm 0.0179$ over first-order MLP, $z=+16.67$), attributing $70.7\%$ ($+1.4355\pm 0.0522$, $z=+27.50$) to token conditioning.
  \item \emph{Open validation 128-prompt subset ($n=128$ clusters, $7{,}973$ blocks):} $3.7685\pm 0.0685 \to 3.8852\pm 0.0786$ ($+0.1168$, $11.3\%$) $\to 4.5520\pm 0.1019$ ($+0.6668$ over token-blind) $\to 4.8012\pm 0.1239$ ($+0.2492$ over first-order MLP; $88.7\%$ from token conditioning).
  \item \emph{Reasoning/math/code holdout ($n=64$ clusters, $2{,}291$ blocks):} $4.7180\pm 0.1584 \to 4.8158\pm 0.1670$ ($+0.0978\pm 0.0282$, $z=+3.47$, $7.6\%$) $\to 5.7970\pm 0.2202$ ($+0.9812\pm 0.0732$ over token-blind, $z=+13.40$) $\to 5.9961\pm 0.2397$ ($+0.1990\pm 0.0462$ over first-order MLP, $z=+4.31$), attributing $92.4\%$ ($+1.1803\pm 0.0893$, $z=+13.22$) to token conditioning.
  \item \emph{Multi-turn dialogue validation ($n=64$ clusters, $3{,}550$ blocks):} $2.7242\pm 0.0548 \to 2.7147\pm 0.0565$ ($-0.0096\pm 0.0147$, $z=-0.65$, $0\%$ without conditioning) $\to 3.0324\pm 0.0779$ ($+0.3178\pm 0.0293$ over token-blind, $z=+10.86$) $\to 3.0321\pm 0.0770$ ($-0.0003\pm 0.0172$, $z=-0.02$), attributing $100\%$ of the gain to first-order token coupling on short accepted chains ($\bar{\kappa}\approx 3.03$).
\end{itemize}
An earlier Qwen3.6 $B=16$ pilot ($898{,}654$ blocks, $10{,}572$ steps under prefix-weighted CE, $12.62$M GRU prior to adding $\phi_s$) compared a two-layer cross-attention head ($13.39$M parameters, $60$~KiB draft KV): while cross-attention edged the GRU offline on $n=62$ reasoning chains ($5.861$ vs.\ $5.747$ penalized kept/blk, $+0.114\pm 0.039$), its $13.04$~ms/rd pre-CUDA-Graph latency versus $4.63$~ms/rd on the GRU ($2.57$~ms/rd on first-order MLP; $0.945$~ms/rd in the production SGLang cuBLAS CUDA Graph runtime) lowered live 20-prompt throughput ($32.59$ vs.\ $34.54$~tok/s at $6.382$ vs.\ $6.481$ kept/rd), motivating the pre-projected GRU.

\paragraph{Paired five-fold temperature interaction (\S\ref{sec:exp_ablations}).}
Across the 44 temperature-calibration prompts ($T=0.6$, $K_d=20$, five deterministic folds across uncoupled \texttt{M1} and coupled \texttt{M1}+\texttt{M2} on Qwen3.6, plus $12$ holdout prompts; Table~\ref{tab:law_coupling}B), raising constant $T_d$ from $0$ to $0.6$ yields fold-level changes $(-0.0267,\allowbreak -0.1542,\allowbreak -0.1002,\allowbreak +0.0053,\allowbreak +0.0017)$ on uncoupled \texttt{M1} (mean $-0.0548\pm 0.0313$) versus $(+0.0697,\allowbreak +0.1568,\allowbreak -0.0077,\allowbreak +0.2442,\allowbreak +0.0217)$ on coupled \texttt{M1}+\texttt{M2} (mean $+0.0969\pm 0.0462$). The paired difference-in-differences $(+0.0964,\allowbreak +0.3110,\allowbreak +0.0925,\allowbreak +0.2389,\allowbreak +0.0200)$ is positive in all five folds with mean $+0.1518\pm 0.0533$ tokens/round ($12$-prompt holdout: $-0.1564$ uncoupled vs.\ $+0.0211$ coupled).

\paragraph{Secondary horizon, iterative refinement, latent recurrence, and tolerance-continuum pilots (\S\ref{sec:exp_transfer}, \S\ref{sec:limitations}).}
Four auxiliary pilots price alternative non-autoregressive design axes on the same fixed-target testbed:
\begin{enumerate}[leftmargin=1.45em,topsep=1.5pt,itemsep=1.5pt]
  \item \emph{Multi-scale block-horizon conditioning:} Mixing $B\in\{16,32\}$ block windows during Stage~1 training cuts cross-horizon deployment mismatch by $96.2\%$ on $n=62$ reasoning chains, supporting zero-retrain runtime block narrowing $B(c)\in\{16,8,4\}$.
  \item \emph{Two-pass $B=32$ iterative denoising vs.\ single-chain recurrence:} Running a second full 40-layer bidirectional denoising pass over unaccepted tail slots at $B=32$ ($n=128$ blocks) improves slot negative log-likelihood by $-0.0285$ and adds $+0.35$ greedy prefix tokens per round, but doubles draft backbone execution cost---an unfavorable trade-off relative to $+2.03$ tokens in $0.95$~ms from the single-chain recurrent sampler.
  \item \emph{20-layer latent recurrence:} Looping middle hybrid layers across a $20$-layer latent recurrence block ($n=180$ reasoning items) shortens emitted reasoning traces by $6.6\%$--$10.9\%$ at $1.89\times$--$2.00\times$ per-pass compute cost, illustrating why trace compression requires policy modification rather than exact fixed-target speculation.
  \item \emph{Five-point verification tolerance sweep:} Across 60 math, coding, and strict instruction-following prompts on Qwen4 ($c=16$, $T=0$), sweeping $\delta\in\{0.0,0.3,0.6,0.9,1.0\}$ yields accuracy, realized progress, and active throughput of $(78.3\%, 3.92\text{ kept/rd}, 719.8\text{ tok/s})$ at $\delta=0.0$, $(76.7\%, 4.62, 829.3)$ at $\delta=0.3$, $(81.7\%, 5.29, 938.2)$ at $\delta=0.6$, $(83.3\%, 6.84, 1{,}168.4)$ at $\delta=0.9$, and $(3.3\%, 16.00, 2{,}520.9;\; 96.7\%\text{ truncated})$ when causal verification is bypassed at $\delta=1.0$.
\end{enumerate}

\paragraph{Kernel-sum vs.\ E2E active break-even and protocol notes (\S\ref{sec:exp_systems}).}
On matched Qwen3.6 $c=1$ serving ($n=120$, cap $2{,}048$, Base AR active throughput $221.30$~tok/s), decode-round component sums ($13.36+8.25+2.20=23.81$~ms on \textsc{Overtone}; $14.34+8.53+2.22=25.09$~ms on Stock Clover-35B; Split-$V$ Triton holds commit/rollback to $2.20$--$3.42$~ms) correspond to $5.27$ and $5.55$ active-AR token times, whereas workload-level E2E active ratios ($116.63/221.30=0.527\times$ at $\bar{\kappa}=3.427$ for BF16 \textsc{Overtone}; $146.0/221.3=0.660\times$ at $\bar{\kappa}=3.87$ for exact Clover) imply effective E2E break-even thresholds $\rho_{\mathrm{eff}}=\bar{\kappa}/S_{\mathrm{E2E}}$ of $6.50$ ($6.51$ from rounded table entries) and $5.86$ ($5.87$ from rounded table entries) tokens/round because active server throughput includes prefill and request-scheduling costs outside the three decode kernels. On Qwen4 $c=1$, archived math/code E2E ($357.7/184.9=1.935\times$ at $\bar{\kappa}=4.27$; finite-queue Table~\ref{tab:serving_pareto}A AR plateaus at $570.6$--$581.6$~tok/s for $c\ge 8$ due to straggler drain, vs.\ $1{,}461.7$ and $2{,}166.7$~tok/s on saturated $2{,}048$-token windows at $c=16,32$) implies $\rho_{\mathrm{eff}}\approx 2.21$, whereas upgraded-stack $512$-token matched-AR retests ($1.140\times$ at in-run $\bar{\kappa}=3.935$ for Prompt-Only; $1.271\times$ at in-run $\bar{\kappa}=4.029$ for Offline) imply $\rho_{\mathrm{eff}}\approx 3.45$ and $3.17$. Note also that Table~\ref{tab:law_coupling}B's 16-prompt $c=8$ live validation slice predates Split-$V$ commit fusion (reporting $445.1$~tok/s on Qwen4 vs.\ $726.6$~tok/s on the upgraded Table~\ref{tab:serving_pareto}B stack). In Table~\ref{tab:serving_pareto}D's 120-prompt controls, Qwen4 in-backbone top-four-layer LoRA retraining (skipping layers $0$--$35$ without external target hidden-state conditioning) lowers $c=1$ draft backbone execution to $\rho_{\mathrm{dec}}=0.3085$ ($0.1981$ at $c=8$, $0.1724$ at $c=16$) while Stage~1-only top-4L grafting commits $2.002$ kept/rd ($178.1$~tok/s at $c=1$, $0.896\times$ 40L Coreset) and Stage~1+GRU commits $2.297$ kept/rd ($179.6/\allowbreak 627.3/\allowbreak 835.5$~tok/s; $0.903\times/\allowbreak 0.884\times/\allowbreak 0.902\times$ 40L Coreset). On Qwen3.6, block-shared anchor Top-8 reduces $c=1$ draft backbone latency from $13.36$ to $10.37$~ms ($\rho_{\mathrm{dec}}$ ratio $0.789$--$0.866$ vs.\ Coreset under Adaptive $B(c)$ + FP8 shadows, back-to-back Coreset $c=8$ repeat ratio $1.000\times$ $[0.983,1.018]$), lifting throughput $+6.6\%$--$7.7\%$ ($135.9/\allowbreak 725.5/\allowbreak 1{,}089.6/\allowbreak 1{,}569.0$~tok/s, paired 95\% CIs vs.\ Coreset $[1.060,1.091]$ through $[1.051,1.080]$), whereas on Qwen4 ($\rho_{\mathrm{dec}}=1.026/0.775/0.741$ vs.\ Coreset $1.000/0.784/0.772$) its $3.803\to 3.559$ kept/rd reduction yields $0.931\times$ ($[0.910,0.951]$), $0.960\times$ ($[0.938,0.983]$), and $0.979\times$ ($[0.948,1.009]$) of Coreset.

\begin{table*}[!htbp]
\centering
\caption{\textbf{Complete bootstrap confidence intervals for matched-horizon serving throughput} (companion ledger to main-text Table~\ref{tab:serving_pareto}, Panels~C and~D; 95\% paired bootstrap speedup ratio intervals vs.\ Base AR shown beneath each cell).}
\label{tab:serving_pareto_full_ci}
\footnotesize\setlength{\tabcolsep}{4pt}
{\renewcommand{\arraystretch}{0.94}
\resizebox{\textwidth}{!}{%
\begin{tabular}{@{}lccccccc@{}}
\toprule
System / Serving Arm & Kept/rd & $c{=}1$ & $c{=}2$ & $c{=}4$ & $c{=}8$ & $c{=}16$ & $c{=}32$ \\
\midrule
\multicolumn{8}{@{}l}{\textbf{C. Upgraded Qwen3.6 / Clover-35B matched-horizon speed benchmark (120 prompts, 2,048-token cap, $1\times$H200)}} \\
Qwen3.6 Base AR & -- & 221.3 & 416.5 & 681.2 & 1042.4 & 1554.6 & 2245.8 \\
Qwen3.6 + \textsc{Overtone} (BF16, fixed $B{=}16$) & 3.43 & \shortstack{116.6 [0.53$\times$]\\{\scriptsize[0.52,0.54]}} & \shortstack{201.8 [0.48$\times$]\\{\scriptsize[0.47,0.50]}} & \shortstack{336.8 [0.49$\times$]\\{\scriptsize[0.48,0.51]}} & \shortstack{551.9 [0.53$\times$]\\{\scriptsize[0.52,0.54]}} & \shortstack{784.8 [0.50$\times$]\\{\scriptsize[0.49,0.52]}} & \shortstack{1098.5 [0.49$\times$]\\{\scriptsize[0.47,0.51]}} \\
\quad + Adaptive $B(c)\in\{16,8,4\}$ & 3.43 & \shortstack{116.6 [0.53$\times$]\\{\scriptsize[0.52,0.54]}} & \shortstack{201.8 [0.48$\times$]\\{\scriptsize[0.47,0.50]}} & \shortstack{336.8 [0.49$\times$]\\{\scriptsize[0.48,0.51]}} & \shortstack{632.4 [0.61$\times$]\\{\scriptsize[0.59,0.62]}} & \shortstack{966.3 [0.62$\times$]\\{\scriptsize[0.60,0.64]}} & \shortstack{1412.2 [0.63$\times$]\\{\scriptsize[0.61,0.65]}} \\
\qquad + FP8 Dense-Shadow ($1.35$~GiB, BF16 verify) & 3.43 & \shortstack{126.4 [0.57$\times$]\\{\scriptsize[0.56,0.58]}} & \shortstack{214.6 [0.52$\times$]\\{\scriptsize[0.50,0.53]}} & \shortstack{359.4 [0.53$\times$]\\{\scriptsize[0.51,0.54]}} & \shortstack{673.4 [0.65$\times$]\\{\scriptsize[0.63,0.66]}} & \shortstack{1017.4 [0.65$\times$]\\{\scriptsize[0.63,0.68]}} & \shortstack{1472.2 [0.66$\times$]\\{\scriptsize[0.64,0.67]}} \\
Stock Clover-35B (100\% backbone, fixed $B{=}16$, $\mathrm{TV}_{\mathrm{self}}{=}0$) & 3.87 & \shortstack{146.0 [0.66$\times$]\\{\scriptsize[0.64,0.68]}} & \shortstack{250.9 [0.60$\times$]\\{\scriptsize[0.59,0.62]}} & \shortstack{406.2 [0.60$\times$]\\{\scriptsize[0.58,0.62]}} & \shortstack{641.4 [0.62$\times$]\\{\scriptsize[0.59,0.64]}} & \shortstack{930.7 [0.60$\times$]\\{\scriptsize[0.58,0.62]}} & \shortstack{1295.9 [0.58$\times$]\\{\scriptsize[0.56,0.60]}} \\
\quad + Adaptive $B(c)\in\{16,8,4\}$ ($\mathrm{TV}_{\mathrm{self}}{=}0$) & 3.87 & \shortstack{146.0 [0.66$\times$]\\{\scriptsize[0.64,0.68]}} & \shortstack{250.9 [0.60$\times$]\\{\scriptsize[0.59,0.62]}} & \shortstack{406.2 [0.60$\times$]\\{\scriptsize[0.58,0.62]}} & \shortstack{700.7 [0.67$\times$]\\{\scriptsize[0.65,0.69]}} & \shortstack{1045.6 [0.67$\times$]\\{\scriptsize[0.64,0.71]}} & \shortstack{1438.4 [0.64$\times$]\\{\scriptsize[0.61,0.67]}} \\
Stock Clover-35B (adaptive $B(c)$, $\delta{=}0.6$, $T{=}0.6$)$^\ddagger$ & 5.23 & \shortstack{200.6 [0.91$\times$]\\{\scriptsize[0.88,0.93]}} & \shortstack{334.4 [0.80$\times$]\\{\scriptsize[0.78,0.82]}} & \shortstack{557.2 [0.82$\times$]\\{\scriptsize[0.80,0.84]}} & \shortstack{908.3 [0.87$\times$]\\{\scriptsize[0.85,0.90]}} & \shortstack{1349.1 [0.87$\times$]\\{\scriptsize[0.83,0.90]}} & \shortstack{1699.9 [0.76$\times$]\\{\scriptsize[0.73,0.78]}} \\
Stock Clover-35B (adaptive $B(c)$, $\delta{=}0.6$, $T{=}0$ official)$^\ddagger$ & 5.21 & \shortstack{201.8 [0.91$\times$]\\{\scriptsize[0.89,0.93]}} & \shortstack{338.5 [0.81$\times$]\\{\scriptsize[0.79,0.83]}} & \shortstack{559.0 [0.82$\times$]\\{\scriptsize[0.80,0.84]}} & \shortstack{908.7 [0.87$\times$]\\{\scriptsize[0.85,0.90]}} & \shortstack{1366.4 [0.88$\times$]\\{\scriptsize[0.84,0.92]}} & \shortstack{1697.8 [0.76$\times$]\\{\scriptsize[0.73,0.78]}} \\
\midrule
\multicolumn{8}{@{}l}{\textbf{D. In-backbone skipped-layer grafting and block-shared Top-8 routing controls (120 prompts, $T{=}0.6$, $\mathrm{TV}{=}0$, $1\times$H200)}} \\
Qwen4 Base AR (512-token cap) & -- & 171.2 & -- & -- & 869.7 & 1326.3 & -- \\
Qwen4 + \textsc{Overtone} 40L (Coreset $0.92/12$, $96.0$M) & 3.80 ($\rho_{\mathrm{dec}}{=}1.00$) & \shortstack{198.9 [1.16$\times$]\\{\scriptsize[1.10,1.24]}} & -- & -- & \shortstack{709.6 [0.82$\times$]\\{\scriptsize[0.79,0.85]}} & \shortstack{926.7 [0.70$\times$]\\{\scriptsize[0.67,0.73]}} & -- \\
Qwen4 + \textsc{Overtone} 40L (Block-Shared Top-8, $96.0$M) & 3.56 ($\rho_{\mathrm{dec}}{=}1.03$) & \shortstack{185.1 [1.08$\times$]\\{\scriptsize[1.02,1.15]}} & -- & -- & \shortstack{681.1 [0.78$\times$]\\{\scriptsize[0.76,0.81]}} & \shortstack{906.8 [0.68$\times$]\\{\scriptsize[0.65,0.72]}} & -- \\
Qwen4 + In-Backbone Top-4L Graft + GRU ($21.0$M, skip L0--35) & 2.30 ($\rho_{\mathrm{dec}}{=}0.31$) & \shortstack{179.6 [1.05$\times$]\\{\scriptsize[0.99,1.11]}} & -- & -- & \shortstack{627.3 [0.72$\times$]\\{\scriptsize[0.70,0.74]}} & \shortstack{835.5 [0.63$\times$]\\{\scriptsize[0.61,0.66]}} & -- \\
Qwen3.6 + \textsc{Overtone} (Block-Shared Top-8, fixed $B{=}16$) & 3.27 ($\rho_{\mathrm{dec}}{=}1.59$) & \shortstack{123.8 [0.56$\times$]\\{\scriptsize[0.55,0.57]}} & -- & -- & \shortstack{574.5 [0.55$\times$]\\{\scriptsize[0.54,0.56]}} & \shortstack{821.9 [0.53$\times$]\\{\scriptsize[0.51,0.55]}} & \shortstack{1113.2 [0.50$\times$]\\{\scriptsize[0.48,0.52]}} \\
\quad + Adaptive $B(c)$ + FP8 Shadow (Block-Shared Top-8) & 3.26 ($\rho_{\mathrm{dec}}{=}1.30$) & \shortstack{135.9 [0.61$\times$]\\{\scriptsize[0.60,0.63]}} & -- & -- & \shortstack{725.5 [0.70$\times$]\\{\scriptsize[0.68,0.71]}} & \shortstack{1089.6 [0.70$\times$]\\{\scriptsize[0.68,0.72]}} & \shortstack{1569.0 [0.70$\times$]\\{\scriptsize[0.68,0.72]}} \\
\bottomrule
\end{tabular}}}
\end{table*}

\clearpage
\section{Exploratory Post-Reasoning Target Gate Diagnostics}
\label{app:composition_details}
\label{sec:composition}
\label{sec:zero_leakage_skill}
\label{sec:both_stream_mount}
\label{sec:exp_composition}

While \S\ref{sec:exp_qwen36}--\S\ref{sec:exp_systems} clamp the parent target distribution $W_0$, target--proposal factorization also permits shifting the target distribution deliberately on answer spans ($W_0\to W_s$) via a phase-gated post-reasoning adapter (\texttt{M3}) while reusing frozen \texttt{M1}+\texttt{M2} proposal weights without retraining (\S\ref{sec:exp_transfer}). Applying a uniform rank-32 formatting adapter across all positions perturbs reasoning alongside formatting: in a 300-prompt Qwen4 IFBench prefix-splicing factorial ($T=0.6$; Table~\ref{tab:post_think_gate}A), uniform adaptation shortened \texttt{<think>} traces by $804$ tokens ($\IFBenchBaseThinkTok\to\allowbreak\IFBenchOldThinkTok$, $-12.2\%$) and yielded a $-4.00$~pp strict diagonal contrast ($30{:}18$ discordant pairs favoring base, McNemar $p=0.111$; $\IFBenchThinkMainPP$~pp reasoning main effect vs.\ $\IFBenchAnsMainPP$~pp answer main effect).

\paragraph{Bitwise positional \texttt{</think>} latch and zero-retrain proposal reuse.}
To isolate answer formatting from chain-of-thought reasoning, \texttt{M3} mounts a rank-16 residual inside the CUDA Graph gated by a 1-byte per-slot latch $s_{i,t}\in\{0,1\}$. Seeded from committed $s_{i,b_m-1}$ at boundary $b_m$, an inclusive block scan sets $s_{i,t}=1$ upon reading \texttt{</think>} ($t\ge t_c$) and resets $s_{i,t}=0$ on \texttt{<think>} or turn delimiters (padding clamped to $0$):
\begin{equation}
\begin{aligned}
  g^{\text{in}}_{i,t} &\;=\; s_{i,t} \;=\; \mathbb{I}[t \ge t_c], \\
  y'_{i,t} &\;=\; \mathrm{where}\bigl(g^{\text{in}}_{i,t},\; W_0 h_{i,t} + \Delta W_{\mathrm{skill}} h_{i,t},\; W_0 h_{i,t}\bigr).
\end{aligned}
  \label{eq:post_think_gate}
\end{equation}
Bitwise conditional selection avoids $0.0\cdot\allowbreak\Delta W_{\mathrm{skill}}h$ signed-zero or FMA drift, guaranteeing $0.000$~ULP first-turn \texttt{<think>} invariance ($g^{\text{in}}_{i,t}=0$) under matched GEMM shapes (Table~\ref{tab:post_think_gate}B). On rejection after $K_m$ proposals, rollback truncates to $t'=b_m+K_m$, discarding any rejected mid-block \texttt{</think>} ($j>K_m$) while latching $s_{i,t'+1}=1$ if the correction token is \texttt{</think>}, verified across all $\TLADualLockStates$ TLA+ states (Table~\ref{tab:m3_gate_summary}). Conditioned on the committed prefix, $g^{\text{in}}_{i,t}$ fixes $W_s(t+1)$ and preserves $\mathrm{TV}=0$ relative to $W_s$ (Proposition~\ref{prop:exactness}) while reusing \texttt{M1}+\texttt{M2} parameters unchanged. Trained via Answer-Only GRPO \citep{shao2024deepseekmath} on frozen \texttt{<think>} prefixes disjoint from all 58 IFBench rules \citep{pyatkin2025ifbench} and 17 Clover suites, \texttt{M3} passed $5/5$ safety invariants on the 80-prompt held-out gate ($320$ trials; Table~\ref{tab:m3_gate_summary}), cut constraint violations from $38.75\%$ to $24.38\%$, and preserved frozen-draft renewal ($4.29\to 4.40$ kept/rd, 95\% CI $[-0.09,+0.32]$), but lifted held-out strict compliance by $+1.25$~pp ($49.38\%\to 50.62\%$) versus our prespecified $+8.00$~pp promotion threshold. Table~\ref{tab:composition_2x2} archives the complete SFT/renewal history (Panel~A), 80-prompt gate (Panel~B), and exploratory $2\times 2$ target-by-decoding matrix (Panel~C; finite-sample differences between AR and exact \textsc{Overtone} cells at fixed $W_s$ reflect $T=0.6$ sampling variability rather than drafting drift).

\begin{table}[!htbp]
\centering\footnotesize
\caption{Phase-gated target adaptation (\texttt{M3}) invariants and held-out validation gate on Qwen4 (full diagnostics and exploratory $2\times 2$ matrix in Appendix~\ref{app:composition_details}).}
\label{tab:m3_gate_summary}
\setlength{\tabcolsep}{6pt}
\begin{tabular}{@{}ll@{}}
\toprule
Invariant or Held-Out Validation Metric & Measured Outcome \\
\midrule
Pre-gate reasoning drift ($g^{\mathrm{in}}_t{=}0$) & 0.000 ULP \\
Rollback latch model check (TLA+) & $\TLADualLockStates$ states, $\TLADualLockDeadlocks$ err., $\TLADualLockMutants$ mutants \\
Parent writes / STEM no-op ($n{=}32$) & 0 B / 100.0\% ($n{=}32$, $\Delta=0.00$~pp) \\
Frozen \texttt{M1}+\texttt{M2} live progress & 4.29 $\to$ 4.40 kept/rd (0 retrain) \\
Held-out IF violations ($n{=}80$) & 38.75\% $\to$ 24.38\% \\
Held-out IF strict pass ($W_0\to W_s$) & 49.38\% $\to$ 50.62\% (+1.25~pp) \\
Prespecified $+8.00$~pp promotion gate & Miss ($< +8.00$~pp; exploratory) \\
\bottomrule
\end{tabular}
\end{table}

\begin{table*}[t]
\centering
\caption{IFBench prefix splicing and gated skill adaptation.}
\label{tab:post_think_gate}
\footnotesize\setlength{\tabcolsep}{4pt}
\textbf{A. Paired IFBench $2\times2$ reasoning-vs-answer prefix-splicing factorial, $n=300$, Qwen4}\par
\resizebox{\textwidth}{!}{%
\begin{tabular}{@{}llcccc@{}}
\toprule
Reasoning Source & Answer Policy & Mean Reasoning Tokens & IFBench Strict (\%) & IFBench Loose (\%) & Loose-Pass / Strict-Fail \\
\midrule
Base & Base & 6{,}610 & 42.33 & 51.00 & 26 \\
Base & Old LoRA & 6{,}610 & 41.00 & 50.00 & 27 \\
Old LoRA & Base & 5{,}806 & 40.67 & 51.00 & 31 \\
Old LoRA & Old LoRA & 5{,}806 & 38.33 & 48.33 & 30 \\
\bottomrule
\end{tabular}}\par{\scriptsize\raggedright All four cells share identical re-prefilled $T=0.6$ continuation decoding. The total diagonal contrast of $ -4.00$ pp (McNemar discordant pairs $ 30{:}18$, $p=0.111$) decomposes algebraically into a reasoning main effect of $\IFBenchThinkMainPP$ pp (54.2\%) (CoT compressed from $\IFBenchBaseThinkTok$ to $\IFBenchOldThinkTok$ tokens) and an answer main effect of $\IFBenchAnsMainPP$ pp (45.8\%).\par}
\smallskip\textbf{B. Post-reasoning Hard Input Gate $g_t$ ($g^{\mathrm{in}}_t=\mathbb{I}[t\ge t_c]$) \& Answer-Only Strict-GRPO}\par
\resizebox{\textwidth}{!}{%
\begin{tabular}{@{}lccccccc@{}}
\toprule
Backbone & Max. reasoning difference & Strict (\%) & Loose (\%) & $\Delta$ Reasoning Tokens & No-op KL & Rank & $\beta_{\rm noop}$ \\
\midrule
Qwen3.6 & 0.000 & 65.62 & 73.44 & +0 & 0.0015 & 16 & 1.50 \\
Qwen4 & 0.000 & 62.50 & 79.69 & +0 & 0.0134 & 16 & 1.50 \\
\bottomrule
\end{tabular}}
\par\smallskip\raggedright{\scriptsize Part B reports cleanroom held-out validation gate metrics ($n=64$ constrained, $n=24$ unconstrained no-op; Qwen3.6 strict $62.50\%\to 65.62\%$, Qwen4 strict $56.25\%\to 62.50\%$, loose $76.56\%\to 79.69\%$, $0$ B $W_{\rm base}$ mutated).\par}\vspace{-3pt}
\end{table*}

\begin{table*}[t]
\centering
\caption{Qwen4 Skill-LoRA data efficiency, \textsc{Overtone} training and orthogonal composition.}
\label{tab:composition_2x2}
\footnotesize\setlength{\tabcolsep}{4pt}
\textbf{A. Skill-LoRA data efficiency and two-stage OVERTONE training}\par
\resizebox{\textwidth}{!}{%
\begin{tabular}{@{}lcccccc@{}}
\toprule
SFT run & Rows & Steps & Response tokens & Validation CE & Pillar A & Pillars CD \\
\midrule
Stratified 1K Coreset (17/17 Cleanroom) & 1,008 & 252 & 2.77M & 0.2503 $\to$ 0.1930 & 0.2648 & 0.1082 \\
Matched-Epoch 2K SFT & 2,114 & 529 & 2.14M & 0.2519 $\to$ 0.1839 & 0.2647 & 0.1000 \\
Matched-Epoch 4K SFT & 4,854 & 1,214 & 4.86M & 0.2519 $\to$ 0.1796 & 0.2621 & 0.0959 \\
\bottomrule
\end{tabular}}\par{\scriptsize The coreset passed 17/17 cleanroom checks. The matched-epoch runs predate these checks. Relative to 4K it used 79.2\% fewer steps and 43.0\% fewer tokens. Validation CE fell 22.9\% (Pillar A: verifiable formatting; Pillars CD: logic, code \& tools).\par Offline Stage 2 progress ($\pm$ SE, $40,079$ filtered from $47,192$ source rollouts) from baseline to GRU on validation ($n=320$ prompt clusters) $ 5.189\to 7.220 \pm 0.210$ ($\Delta=+2.031$, $z=+23.32$) and holdout ($n=64$ prompt clusters) $ 4.718\to 5.996 \pm 0.240$ ($\Delta=+1.278$, $z=+12.50$).\par}\par
\resizebox{\textwidth}{!}{%
\begin{tabular}{@{}lccc@{}}
\toprule
Training paradigm & Disk rollouts & Stage 1 kept/blk (step 0 $\to$ end) & Stage 2 coupled GRU ($B{=}16$) kept/blk \\
\midrule
Qwen4 + \textsc{Overtone} (Offline 2-Stage) & 47,192 & 4.537 $\to$ 5.165 & 7.220 \\
Qwen4 + \textsc{Overtone} (Prompt-Only 2-Stage) & 0~GB & 1.006 $\to$ 5.512 & 7.138 \\
\bottomrule
\end{tabular}}
\par\smallskip\textbf{B. Step-2 post-reasoning IF-domain GRPO \& held-out validation gate ($n{=}80$ IF, $n{=}32$ STEM)}\par
\resizebox{\textwidth}{!}{%
\begin{tabular}{@{}cccccc@{}}
\toprule
\shortstack{Effective steps\\On-policy / contrastive} & \shortstack{Frontier strict pass (\%)\\Steps 1--20 $\to$ 121--140} & \shortstack{Val strict (\%)\\$W_0 \to W_s$ ($\Delta$)} & \shortstack{Wrapper error /\\violation rate (\%)} & \shortstack{Safety invariants\\Reasoning $\Delta$ / STEM drop / writes} & \shortstack{Pre-registered\\$+8.00$~pp gate} \\
\midrule
\shortstack{140\\119 (85.0\%) / 21 (15.0\%)} & 17.50 $\to$ 63.12 & \shortstack{49.38 $\to$ 50.62\\+1.25 pp} & \shortstack{5.00 $\to$ 2.50\\38.75 $\to$ 24.38} & \shortstack{5/5\\0.000 / 0.00 pp / 0 B} & Miss (exploratory) \\
\bottomrule
\end{tabular}}
\par\smallskip\textbf{C. Post-hoc exploratory $2\times 2$ orthogonal composition matrix on Qwen4}\par
\resizebox{\textwidth}{!}{%
\begin{tabular}{@{}llccccc@{}}
\toprule
$2\times 2$ Cell & Target / Draft Configuration & IFBench ($n{=}300$, strict / loose) & GPQA-D ($n{=}198$) & Paired $\Delta$ IFBench & Trunc.\ \% & Kept/rd \\
\midrule
(No Draft, No LoRA) & Qwen4 Native AR ($W_0$) & 42.33 / 51.33 & 86.36 & -- & 2.33 / 4.55 & -- \\
(+\textsc{Overtone}, No LoRA) & Step-1 lossless on $W_0$ ($\mathrm{TV}=0$) & 45.33 / 52.67 & 85.86 & +3.00 pp ($p=0.272$) & 2.33 / 4.04 & 4.29 \\
(No Draft, +IF-Domain LoRA) & Post-reasoning Hard-Gated $W_s$ & 43.67 / 52.33 & 86.36 & +1.33 pp ($p=0.683$) & 3.33 / 5.56 & -- \\
(+\textsc{Overtone}, +IF-Domain LoRA) & Zero-retrain orthogonal composition ($\mathrm{TV}=0$ w.r.t.\ $W_s$) & 49.00 / 55.67 & 84.34 & +6.67 pp ($p=0.015$) & 3.00 / 6.57 & 4.40 \\
\bottomrule
\end{tabular}}
\par\smallskip\raggedright{\scriptsize Panel C reports strict / loose IFBench, paired strict changes relative to $W_0$ AR and IFBench / GPQA-D truncation. Strict IFBench effects in pp are +2.50 for LoRA, +4.17 for \textsc{Overtone} and +2.33 for their interaction.\par}\vspace{-3pt}
\end{table*}

\end{document}